\documentclass[letterpaper]{article} % DO NOT CHANGE THIS
\newif\ifnumericcitations
\numericcitationsfalse
\newif\ifalphabeticalbibliography
\alphabeticalbibliographytrue
\ifnumericcitations
  \PassOptionsToPackage{numbers,sort&compress}{natbib}
\fi
\usepackage{aaai2027}  % DO NOT CHANGE THIS
\usepackage[hyphens]{url}  % DO NOT CHANGE THIS
\usepackage{graphicx} % DO NOT CHANGE THIS
\usepackage{natbib}  % DO NOT CHANGE THIS AND DO NOT ADD ANY OPTIONS TO IT
\usepackage{caption} % DO NOT CHANGE THIS AND DO NOT ADD ANY OPTIONS TO IT
\usepackage{algorithm}
\usepackage{algorithmic}

\usepackage{newfloat}
\usepackage{listings}
\DeclareCaptionStyle{ruled}{labelfont=normalfont,labelsep=colon,strut=off} % DO NOT CHANGE THIS
\floatstyle{ruled}
\newfloat{listing}{tb}{lst}{}
\floatname{listing}{Listing}

\usepackage{booktabs}

\title{The Matched-Outcome Paradox: Minimax Topologies \\for Credit Assignment in Verifiable RL}

\author{
    Guhan Chen\textsuperscript{\rm 1}\equalcontrib,
    Zixiong Yu\textsuperscript{\rm 2}\equalcontrib,
    Bohan Li\textsuperscript{\rm 1},\\
    Hejin Wang\textsuperscript{\rm 1},
    Songtao Tian\textsuperscript{\rm 1},
    Yexin Xie\textsuperscript{\rm 3},
    Peng Yuan\textsuperscript{\rm 2},
    Xiaojun Meng\textsuperscript{\rm 2}\corresponding
}
\affiliations{
    \textsuperscript{\rm 1}Tsinghua University\qquad
    \textsuperscript{\rm 2}Huawei Large Model Data Technology Lab\thanks{Work done while some authors were interns/postdocs at Huawei.}\qquad
    \textsuperscript{\rm 3}Nanjing University\\
    \texttt{chen-gh23@mails.tsinghua.edu.cn}\quad\texttt{yuzx19@tsinghua.org.cn}\\
    \texttt{\{libh19,wanghj20,tiansongtao.2020\}@tsinghua.org.cn}\\
    \texttt{xieye-xin@qq.com}\quad \texttt{\{yuanpeng126,xiaojun.meng\}@huawei.com}
}

\usepackage{amsmath,amssymb,amsthm,mathtools,bm}
\usepackage{microtype}
\usepackage{enumitem}
\usepackage{array}
\usepackage{flafter} 
\newtheorem{theorem}{Theorem}
\newtheorem{proposition}[theorem]{Proposition}
\newtheorem{lemma}[theorem]{Lemma}
\newtheorem{corollary}[theorem]{Corollary}
\newtheorem{assumption}{Assumption}
\theoremstyle{definition}
\newtheorem{definition}[theorem]{Definition}
\newtheorem{example}{Example}
\theoremstyle{remark}
\newtheorem{remark}[theorem]{Remark}

\newcommand{\E}{\mathbb{E}}

\newcommand{\R}{\mathbb{R}}
\newcommand{\F}{\mathbb{F}}
\newcommand{\ind}{\mathbf{1}}
\newcommand{\norm}[1]{\left\lVert #1\right\rVert}

\newcommand{\softmax}{\operatorname{softmax}}

\newcommand{\one}{\mathbf{1}}
\newcommand{\cq}{c_q}
\newcommand{\leff}{\ell^{\mathrm{eff}}}

\newcommand{\appref}[2]{Appendix~\ref{#1}}
\newcommand{\figfiveref}{Figure~\ref{fig:numerical-illustration}}
\newcommand{\figsixref}{Figure~\ref{fig:matched-statistics}}

\usepackage[colorlinks=true, allcolors=blue, hypertexnames=false]{hyperref}

\begin{document}
\maketitle

\begin{abstract}
In reinforcement learning with verifiable rewards, a pool of training tasks is often judged by the statistics of its correctness outcomes. We show that the success rate, the reward variance, and the fraction of sampled groups with mixed outcomes do not determine how fast policy gradient learns. In a selector model, a task of order $h$ consists of $h$ primitives, each requiring a choice among $d$ candidates; it succeeds with certainty when all choices are correct and otherwise succeeds by chance with a fixed probability. At uniform initialization, for every fixed task order $h$, the three outcome statistics converge to limits independent of $h$, while the population gradient flow takes time $\Theta(d^h)$. What matters is how many primitives of a task are still unknown when it is trained. For a family of equality tasks, we define the reward-leap order $k$, the largest number of new primitives introduced at any stage under the best ordering, and prove that $d^k$ is the optimal rate over all adaptive allocations of a unit training budget, attained up to constant factors by a predetermined schedule. For pairwise tasks on a graph $G$ without isolated vertices, with $r$ primitives in $c(G)$ connected components, the optimal time is $\Theta(c(G)d^2+(r-2c(G))d)$. Finite-batch REINFORCE simulations match these predictions without fitted parameters; this agreement also holds for general verifiers and under a group-relative baseline. A one-layer Transformer trained from scratch shows the same effects.
\end{abstract}

\begin{links}
    \link{AAAI 2027 paper}{}Accepted for publication in the conference proceedings (to appear).
\end{links}

\section{Introduction}
Recent advances in artificial intelligence (AI) span large language model (LLM) reasoning and agent systems \citep{brown2020languagemodelsfewshotlearners,liu2026robotthinkresourceawarereasoning,liu-etal-2026-rcr,wu2026toolaugmentedpolicyoptimizationsynergizing}, computer vision \citep{Wang2025SERC,tian2026curvatureadaptiveconsistencyflowmatching}, multimodal perception and action \citep{lei-etal-2024-uni,li2025lionfsfastslow,drama2026}, and scientific or engineering applications \citep{HealthMamba,wang2026Teacher,wang2026tracingloralearnscontinual,liu2026llmsqft}. This progress reflects not only improvements in model architectures~\citep{vaswani2023attentionneed,yu2026energymamba,yu2026branch} and training data \citep{rao2025data}, but also advances in learning theory \citep{li2024eigenvalue,Jin2026StudentLearns,tian2026mddoanalyticalspectraloperator} and training paradigms \citep{schulman2017ppo,chen2026cordcoupledrolloutsblind,hao2026learninginteractionexperiencelocalized}. Among these paradigms, reinforcement learning (RL) has emerged as a key approach to advancing LLM reasoning by using outcome feedback to update policies. Yet, as reasoning tasks grow in compositional complexity, a fundamental question arises: how do reward feedback and task structure jointly shape the acquisition of complex reasoning skills?

Reinforcement learning with verifiable rewards (RLVR) makes this question concrete. It trains a model on tasks with automatically verifiable outcomes: the model carries out a multi-step reasoning process or action sequence, and a verifier checks whether the resulting outcome meets the task criterion. A policy-gradient method such as REINFORCE, PPO, or a group-relative variant then uses this feedback to update the policy \citep{williams1992reinforce,schulman2017ppo,shao2024deepseekmath}. Outcome-based verifiers provide reliable feedback and have long been used to evaluate and rank candidate solutions, particularly in mathematical reasoning \citep{cobbe2021verifiers,rao-etal-2026-mining}. However, outcome feedback is coarse and often sparse; studies on step-level supervision and fine-grained reward signals further highlight the importance of feedback granularity and location \citep{lightman2023verify,liu2026metacognitivememorypolicyoptimization}. Classical remedies for sparse rewards, such as reward shaping, intrinsic motivation, count-based bonuses, and hindsight relabeling, modify the reward signal or the sampled experience \citep{ng1999shaping,pathak2017curiosity,bellemare2016counts,burda2018rnd,andrychowicz2017her}. With the verifier and reward mechanism fixed, however, the optimizer must assign credit to individual components of a multi-step computation using only terminal outcome feedback. This leaves open the question of which tasks to train on and when.

Because the reward indicates whether a task succeeds, the natural way to assess a pool of training tasks is through its outcome statistics. A pool may appear informative when its success rate is neither close to zero nor one, corresponding to high reward variance~\citep{jiang2025vcrlvariancebasedcurriculumreinforcement}. Group-relative estimators also rely on mixed groups of rollouts, containing both successes and failures, because subtracting the group mean reward yields zero advantages when all rollouts in a group have the same outcome \citep{shao2024deepseekmath,zhou2026grpo}. Curricula and data-selection rules similarly rely on signals such as success rate, loss, and confidence \citep{bengio2009curriculum,graves2017automated,schaul2016prioritized,rao-etal-2026-dynamic,chen-etal-2026-diag}.

Several lines of work suggest that these statistics do not tell the whole story. Recent analyses of RLVR show that outcome-based learning depends on the distribution of simple examples and on compositional structure \citep{ranmilo2026outcome,barzilai2026compositional,rajaraman2026learningreasoncurriculumii}. Other studies characterize RLVR training dynamics, including the emergence of implicit curricula \citep{huang2026implicit,wang2026linear,deng2026rearl}. In learning theory, the cost of learning sparse functions with gradient methods is governed by how many relevant variables must be identified simultaneously \citep{abbe2022merged,abbe2023leap}. For parity targets, curricula have been shown to change this cost provably \citep{cornacchia2023parities,abbe2023curriculum}. Yet two questions remain open: whether task pools with matching success rates, reward variances, and mixed-group frequencies are learned equally quickly by policy gradient, and which task schedules are optimal under a fixed training budget.

In this work, we address both questions using a \textit{selector model} for compositional tasks. Each task (of order $h$) combines $h$ basic capabilities (called primitives), each with one correct choice among $d$ candidates. We focus on \textit{equality tasks}, which succeed with certainty when all choices are correct and with a fixed probability otherwise. A finite-field construction provides a concrete realization of this reward structure. Section~\ref{sec:two-axes} formalizes this setup. We summarize our main contributions as follows.

\begin{itemize}[leftmargin=*,nosep]
    \item We show that outcome statistics do not determine the learning time. At initialization, all three statistics have asymptotic limits that are independent of the fixed order $h$ (Lemma~\ref{lem:selector-reward} and Corollary~\ref{cor:mixed-groups}), while the population gradient flow needs time $\Theta(d^h)$ to learn an order-$h$ task, because the signal for one primitive is scaled by the probability $d^{-(h-1)}$ that the other selections are correct (Theorem~\ref{thm:direct-flow}). We call this the matched-outcome paradox.
    \item The cost of a task therefore depends on how many of its primitives are still unknown when it is trained. For a finite family of equality tasks, we define the reward-leap order $k$, the largest number of new primitives introduced at any stage under the optimal ordering, and prove that $d^k$ is the optimal rate over all adaptive allocations of a unit training budget, attained by a predetermined schedule (Theorem~\ref{thm:intrinsic-core}). For pairwise tasks, the optimal time is of order $d^2$ per connected component of the task graph plus $d$ per further primitive (Corollary~\ref{cor:pairwise-staircase}).
    \item We extend the analysis to general verifiers, in which a learned primitive can also cancel the signal for the others. Under a condition that excludes such cancellation, the learning time of a stage is governed by its effective order, the lowest degree of a nonzero term containing a new primitive after the learned primitives are substituted (Theorem~\ref{thm:leap-flow}).
\end{itemize}
Finite-batch REINFORCE simulations in the selector model match these predictions without fitted parameters, also for general verifiers and for a group-relative baseline, and a one-layer Transformer shows the same effects (Section~\ref{sec:experiments}).

\section{Related Work}
\label{sec:related}

\paragraph{Curricula and Example Difficulty.} Curriculum learning methods typically schedule tasks according to their difficulty~\citep{liu-etal-2024-curriculum,jiang2026difficulty}, which can be estimated from success rates, item response models, confidence, forgetting, prediction depth, reasoning-tree structure, or direct assessment by LLMs~\citep{lalor2016irt,swayamdipta2020cartography,toneva2019forgetting,baldock2021difficulty,wang2026scheduling,yu-etal-2026-mathagent}. In our setting, tasks with learning costs of order $d^2$ and $d^4$ have identical limiting outcome statistics at uniform initialization. Our schedule is computed from the sets of primitives that the tasks involve. For parity targets, \citet{cornacchia2023parities} and \citet{abbe2023curriculum} prove that a curriculum changes the cost of learning one family, and we characterize the optimal exponent for every fixed family of equality tasks.

\paragraph{Leap Complexity and Statistical Queries.} Statistical-query theory separates learning problems by the correlations available to the algorithm, with parity as the canonical obstruction \citep{kearns1998sq,blum1994weakly,blum2003noise,feldman2017characterization}, and results on juntas and sparse parities show a strong dependence on the number of relevant variables \citep{mossel2004juntas,daniely2020parities}. For gradient methods, negligible gradient information, the merged-staircase property, and leap complexity relate learnability to the degree at which new coordinates first appear \citep{shalevshwartz2017failures,abbe2022merged,abbe2023leap}. If the task supports are read as monomials on the Boolean cube, our reward-leap order has the combinatorial form of their leap complexity. The results are of a different kind. We study binary-reward tasks whose share of the training is chosen by a controller, and we prove a lower bound over all adaptive controls together with a matching schedule.

\paragraph{Policy Gradient and Bandits.} The variance of policy-gradient estimates and their approximation error are well studied \citep{wu2018variance,agarwal2021policy}, and the gradient noise scale predicts when a larger batch stops giving proportional progress \citep{mccandlish2018large,shallue2019parallelism}. Recent theory for RLVR studies compositional transfer, entropy dynamics, and the training dynamics of outcome-conditioned updates in structured models \citep{huang2026implicit,barzilai2026compositional,ranmilo2026outcome,hao-etal-2026-rethinking,wang2026linear}. We ask a complementary question: how does task structure govern the learning time from uniform initialization when the correct choices are hidden? Partial monitoring and linear bandits optimize queries when the reward basis is observed \citep{kirschner2020partial,xu2018linear}, and multi-task and sparse linear bandits assume a linear or explicitly shared representation \citep{moradipari2022feature,du2023multitask}. In the selector model, equality tasks share primitives, but the conditional expected reward depends on a product of hidden correctness indicators rather than a linear function of a known representation.

\section{Equality Tasks in the Selector Model}
\label{sec:two-axes}
Many real-world tasks require multiple capabilities to solve different parts~\citep{QI2023Whatisthelimitation,wang2024can}. We call these basic capabilities primitives. A task is guaranteed to succeed when all parts are solved correctly, yet may still succeed by chance despite errors in some parts. Although these parts are generally coupled, analytical tractability motivates stronger structural assumptions: primitive correctness events are mutually independent, each primitive requires selecting one correct option from $d$ candidates, and the accidental success probability given any error is fixed at $1/q$. For example, in an idealized multi-clue puzzle, each independent sub-puzzle yields one clue. The final answer is determined only when all clues are correct; otherwise, the prediction reduces to a uniform guess among $q$ possible answers.
\subsection{The Selector Model}
\label{sec:model}

We formalize the foregoing model. Fix a chance parameter $q>1$, a selector dimension $d\ge2$, and a number of primitives $r$. Each primitive $i$ has a latent correct choice $j_i\in[d]$. A task is specified by a nonempty support $S\subseteq[r]$, the set of primitives it involves, and its order is $h=|S|$. 

The policy has one softmax selector per primitive. The selector of primitive $i$ has logits $\theta_i\in\R^d$ and independently draws a choice $I_i\sim p_i=\softmax(\theta_i)$. Let $Z_i=\ind\{I_i=j_i\}$ indicate whether primitive $i$ chooses correctly, and let $\pi_i:=p_{i,j_i}=\Pr(Z_i=1)$ denote its competence. Each episode returns a binary terminal reward $R_S\in\{0,1\}$. In this section, we consider equality tasks, named after the exact-match verifier in the finite-field construction of Example~\ref{ex:finite-field}.

\begin{assumption}[Equality tasks]
\label{ass:equality}
Given choices $I_S=(I_i)_{i\in S}$, a task with support $S$ returns reward one with probability
\[
    \Pr(R_S=1\mid I_S)=\textstyle\frac1q+\cq\prod_{i\in S}Z_i,
    \qquad \cq=1-\frac1q.
\]
\end{assumption}

The variables $Z_i$ are used only for analysis and are not observed by the policy. 
Assumption~\ref{ass:equality} models exact-match checking of a final answer \citep{cobbe2021verifiers,shao2024deepseekmath}. The answer is correct when all $h$ steps are, and otherwise it matches the reference only by chance, with probability $1/q$. Section~\ref{sec:effective-order} replaces Assumption~\ref{ass:equality} by an arbitrary function of the correctness of the primitives.

\begin{lemma}[Expected reward]
\label{lem:selector-reward}
Under Assumption~\ref{ass:equality}, every task with support $S$ has the expected reward
\begin{equation}
    \textstyle J_S(\theta)=\E[R_S]
    =\frac1q+\cq
      \prod_{i\in S}\pi_i.
    \label{eq:selector-objective}
\end{equation}
\end{lemma}

Lemma~\ref{lem:selector-reward} follows by total expectation and independence of the selectors. The reward rule is realized exactly by a deterministic verifier.

\begin{example}[Finite-field equality verifier]
\label{ex:finite-field}
Let $q$ be a prime power. In every episode, draw features $X_i=(X_{i1},\ldots,X_{id})\sim\operatorname{Unif}(\F_q^d)$ independently across primitives and independently of the selectors. A coefficient vector $\alpha\in\F_q^r$ with support $S$ defines the target $Y_\alpha=\sum_{i\in S}\alpha_iX_{i,j_i}$ and the policy answer $\widehat Y_\alpha=\sum_{i\in S}\alpha_iX_{i,I_i}$, and the verifier returns $R_S=\ind\{\widehat Y_\alpha=Y_\alpha\}$. If every choice in $S$ is correct, the answer is correct. Otherwise the error $\widehat Y_\alpha-Y_\alpha$ is uniform on $\F_q$, and the answer is correct with probability $1/q$ (\appref{app:proofs}{C}).
\end{example}

At uniform initialization ($\pi_i=1/d$), a task of order $h$ has $\E[R_S]=1/q+\cq d^{-h}$. Almost all successes are then chance successes, and the order of the task enters the reward only through the product $\prod_{i\in S}\pi_i$.

\begin{assumption}[Population flow]
\label{ass:flow}
Every selector starts from $\theta_i(0)=0$, that is, from the uniform policy, and the logits follow at unit rate the gradient ascent flow
\[
    \textstyle\dot\theta_i(t)=\sum_{S}w_S(t)\,\nabla_{\theta_i}J_S\bigl(\theta(t)\bigr),
\]
where $J_S$ is the expected reward of task $S$ and the training weights satisfy $w_S(t)\ge0$ and $\sum_Sw_S(t)\le1$. Direct training of a task puts $w_S\equiv1$ on it.
\end{assumption}

Assumption~\ref{ass:flow} is the population limit of policy gradient. REINFORCE with a constant baseline is unbiased for $\nabla_\theta J_S$ \citep{williams1992reinforce}, so gradient ascent with step size $\eta$ follows the flow up to sampling noise, which a larger batch reduces \citep{mccandlish2018large}, with $t$ equal to $\eta$ times the number of steps. Exact-gradient and gradient-flow analyses rest on the same idealization \citep{agarwal2021policy,abbe2022merged,abbe2023leap,chen2024randominit,yu2025divergence}. Section~\ref{sec:experiments} replaces Assumption~\ref{ass:flow} by finite-batch REINFORCE.

\subsection{Direct Training and the Matched-Outcome Paradox}
\label{sec:discoverability}

We first consider direct training of a single task of order $h$. By symmetry, all primitives of the task share a common competence $\pi(t)$, with the remaining probability mass distributed equally among the $d-1$ incorrect choices. The resulting gradient flow reduces to a one-dimensional ODE.

\begin{theorem}[Direct training]
\label{thm:direct-flow}
Under Assumptions~\ref{ass:equality} and~\ref{ass:flow},
\begin{equation}
    \textstyle\dot\pi
    =\cq\frac{d}{d-1}\pi^{h+1}(1-\pi)^2,
    \qquad \pi(0)=\frac1d.
    \label{eq:pi-flow}
\end{equation}
For any fixed threshold $a\in(0,1)$ and $d>1/a$, the hitting time $T_h(a)=\inf\{t:\pi(t)\ge a\}$ satisfies
\begin{equation}
    T_h(a)
    =\frac{d-1}{\cq d}
      \int_{1/d}^{a}\frac{du}{u^{h+1}(1-u)^2}
    =\Theta_{q,a,h}(d^h).
    \label{eq:direct-time}
\end{equation}
\end{theorem}

The power $\pi^{h+1}$ in \eqref{eq:pi-flow} has two sources. The softmax parametrization contributes $\pi^2$, and the competences of the other $h-1$ primitives of the task contribute $\pi^{h-1}$. Almost all of the time in \eqref{eq:direct-time} is spent near the uniform initialization. For any fixed $0<b<a$, the time from competence $b$ to $a$ is bounded independently of $d$, whereas reaching $b$ already takes time of order $d^h$. In particular, learning one new selector costs $d$, and learning two selectors jointly costs $d^2$. A numerical evaluation of \eqref{eq:direct-time} for $h\le4$ recovers the exponents (\figfiveref). The next result shows that the reward statistics do not reflect this cost.

\begin{corollary}[Matched-outcome paradox]
\label{cor:mixed-groups}
Under Assumptions~\ref{ass:equality} and~\ref{ass:flow}, fix $q$ and $h$, and let $K\ge2$ independent episodes of a task form a group. At uniform initialization, as $d\to\infty$,
\[
  \textstyle\E[R_S]\to\frac1q,
  \qquad
  \operatorname{Var}(R_S)\to\frac{q-1}{q^2},
\]
and the probability that the group contains at least one success and one failure satisfies
\[
 1-J_S^K-(1-J_S)^K
 \longrightarrow 1-q^{-K}-(1-q^{-1})^K>0.
\]
None of these limits depends on $h$, whereas $T_h(a)=\Theta_{q,a,h}(d^h)$ for every fixed $a\in(0,1)$.
\end{corollary}

Since the reward is binary, every statistic of the rewards of independent episodes depends on the task only through $J_S$, so each one that is continuous in $J_S$ has a limit that does not depend on $h$. For $q=3$ and $K=8$, the three limits are $1/3$, $2/9$, and $1-3^{-8}-(2/3)^8=0.9608$ for every $h$. A diagnostic based on any of them therefore reports the same value whether the cost of the task is $d^2$ or $d^4$.

\subsection{Stages and the Reward-Leap Order}

Theorem~\ref{thm:direct-flow} suggests that the cost of a task is determined by the number of its primitives that are still unknown when it is trained. A task that shares primitives with tasks already learned is cheaper, because the learned competences no longer suppress the gradient signal for the remaining primitives. We now make this precise for a family of equality tasks and a controller that decides which tasks to train.

\begin{example}[Running example]
\label{ex:running}
Take three primitives and the tasks $\{1,2\}$, $\{2,3\}$, and $\{1,2,3\}$. Training $\{1,2,3\}$ directly from uniform initialization costs $\Theta(d^3)$ by Theorem~\ref{thm:direct-flow}. Training $\{1,2\}$ first costs $\Theta(d^2)$ and brings primitives 1 and 2 to competence $a$. The task $\{2,3\}$ then gives primitive 3 the derivative $\cq\pi_2\ge\cq a$ and costs only $\Theta(d)$, for a total of $\Theta(d^2)$.
\end{example}

\begin{definition}[Stages and reward-leap order]
\label{def:intrinsic-leap}
Let $\mathcal H$ be a finite family of nonempty task supports and let $P_{\mathcal H}=\bigcup_{S\in\mathcal H}S$ be the set of primitives it involves. For a sequence $\sigma=(S_1,\ldots,S_m)$ of supports in $\mathcal H$, let $D_0=\varnothing$, $D_j=\bigcup_{s\le j}S_s$, and
\[
    N_j=S_j\setminus D_{j-1},\quad
    O_j=S_j\cap D_{j-1},\quad
    \ell_j=|N_j|.
\]
The sequence is covering if $D_m=P_{\mathcal H}$, and its $j$-th \emph{stage} trains $S_j$, whose primitives in $N_j$ are new and those in $O_j$ were trained in earlier stages. A covering sequence is a \emph{peeling} sequence if every $S_j$ introduces the fewest new primitives among the tasks that introduce at least one. The \emph{reward-leap order} is
\begin{equation}
    \mathsf L(\mathcal H)
    :=\min_{\sigma\text{ covering}}\,
      \max_j\ell_j.
    \label{eq:intrinsic-leap}
\end{equation}
\end{definition}

Thus $\mathsf L(\mathcal H)$ is the largest number of new primitives in a stage along the best covering sequence. In Example~\ref{ex:running}, the sequence $(\{1,2\},\{2,3\})$ introduces two new primitives and then one, whereas every sequence that starts with $\{1,2,3\}$ introduces three at once. Hence the reward-leap order is two.

The next proposition shows that peeling attains the minimum in \eqref{eq:intrinsic-leap}. It also gives a certificate that every covering sequence has to introduce $\mathsf L(\mathcal H)$ new primitives at some stage, which is what a lower bound needs.

\begin{proposition}[Peeling--core duality]
\label{prop:duality}
For every finite family $\mathcal H$ of nonempty supports,
\begin{equation}
    \mathsf L(\mathcal H)=
    \max_{\varnothing\ne U\subseteq P_{\mathcal H}}
    \min_{S\in\mathcal H:\,S\cap U\ne\varnothing}|S\cap U|,
    \label{eq:peeling-core-duality}
\end{equation}
and every peeling sequence $S_1,\ldots,S_m$ attains the minimum in \eqref{eq:intrinsic-leap}, with $m\le|P_{\mathcal H}|$ and $1\le\ell_j\le\mathsf L(\mathcal H)$. We call a maximizing set $U$ a \emph{core}.
\end{proposition}

Since every task that meets a core contains at least $\mathsf L(\mathcal H)$ of its primitives, no ordering of the tasks can introduce the primitives of a core in smaller groups. In Example~\ref{ex:running}, the three primitives form a core with $\mathsf L(\mathcal H)=2$.

\subsection{The Reward-Leap Order Sets the Optimal Rate}

We now show that $d^{\mathsf L(\mathcal H)}$ is the optimal rate.

\begin{definition}[Control]
\label{def:control}
A control assigns to every task $S\in\mathcal H$ a training weight $w_S(t)\ge0$ with $\sum_{S\in\mathcal H}w_S(t)\le1$, which may be any measurable function of time and of the past and current states, and the trajectory of Assumption~\ref{ass:flow} is understood in the Carath\'eodory sense. For $1/d<a<1$, the hitting time of a control $w$ is $T(w)=\inf\{t:\min_{i\in P_{\mathcal H}}\pi_i(t)\ge a\}$, and the optimal time is $T^\star=\inf_wT(w)$.
\end{definition}

In expectation, $w_S(t)$ plays the role of the probability that a minibatch draws task $S$, and the unit-mass constraint fixes the amount of training per unit time, which makes the hitting times of different controls comparable. Under Assumptions~\ref{ass:equality} and~\ref{ass:flow}, the logits follow the gradient of the weighted objective
\begin{equation}
 \textstyle   F_t(\pi)=\cq\sum_{S\in\mathcal H}w_S(t)
      \prod_{i\in S}\pi_i.
    \label{eq:unit-task-control}
\end{equation}

\begin{theorem}[Optimal schedules]
\label{thm:intrinsic-core}
Under Assumptions~\ref{ass:equality} and~\ref{ass:flow}, let $\mathcal H$ be a finite family of tasks, let $k=\mathsf L(\mathcal H)$, let $h_{\max}$ be the largest order of a task in $\mathcal H$, and let $S_1,\ldots,S_m$ be a peeling sequence. Then the optimal time of Definition~\ref{def:control} satisfies
\begin{equation}
\begin{aligned}
    \frac{d-1}{\cq d}\frac{d^k-a^{-k}}{k}
    &\le T^\star
    \le \textstyle\sum\limits_{j=1}^m\tau_{\ell_j} = O(d^k),\\
    \tau_\ell&:=a^{-h_{\max}}\,T_\ell(a),
\end{aligned}
    \label{eq:intrinsic-minimax-bounds}
\end{equation}
where $T_\ell(a)$ is the direct-training time \eqref{eq:direct-time} of a task of order $\ell$. Thus, for a fixed family $\mathcal H$ and fixed $q$ and $a$, $T^\star=\Theta_{q,a,\mathcal H}(d^k)$.
\end{theorem}

The lower bound holds even if all selectors outside a core are given perfect competence for free. The upper bound requires no parameter freezing and is attained by giving unit mass to $S_j$ for a duration $\tau_{\ell_j}$, one stage after another along the peeling sequence. Since the lower bound is at least $(1-a)^2T_k(a)$, the optimal time lies between the direct-training time of a single task of order $k$ and the summed direct-training times of the peeling stages, up to the factors $(1-a)^2$ and $a^{-h_{\max}}$. The ratio of the two bounds is at most $m\,a^{-h_{\max}}(1-a)^{-2}$, which is the only way in which the family enters the constants. In Example~\ref{ex:running}, the peeling sequence $(\{1,2\},\{2,3\})$ attains $\tau_2+\tau_1=\Theta(d^2)$.

\paragraph{Proof Sketch.} For the lower bound, let $U$ be a core and $M_U(t)=\max_{i\in U}\pi_i$. Whatever the control does, every task that reaches a primitive of $U$ multiplies its derivative by at least $k-1$ further competences of $U$, and the upper Dini derivative of $M_U$ satisfies
\begin{equation}
  \textstyle  D^+M_U(t)\le \cq\frac d{d-1}M_U(t)^{k+1}.
    \label{eq:core-dini-main}
\end{equation}
Integrating from $1/d$ gives the $\Omega(d^k)$ bound for every control. For the upper bound, the flow of $F_t$ never decreases a competence. Competences that have reached $a$ stay above $a$ without freezing, and during stage $j$, the derivative of $F_t$ with respect to each new competence is at least $\cq a^{h_{\max}}\pi^{\ell_j-1}$, which gives the duration $\tau_{\ell_j}$. The full proof is in \appref{app:proofs}{C}.

Theorem~\ref{thm:intrinsic-core} treats the family as fixed. Its constants may grow with the number of tasks, and its lower bound charges a single core. For pairwise tasks, we charge the first pair of every connected component and every further primitive separately, and the bounds hold with constants that do not depend on the graph.

\begin{corollary}[Pairwise tasks]
\label{cor:pairwise-staircase}
Under Assumptions~\ref{ass:equality} and~\ref{ass:flow}, let every task of $\mathcal H$ involve two primitives, and view the tasks as the edges of a graph $G=([r],E)$ without isolated vertices, with $c(G)$ connected components. For every fixed $q$ and every $a\in(0,1)$ with $d>a^{-1}$, the optimal time of Definition~\ref{def:control} satisfies
\begin{equation}
    T^\star(G)=\Theta_{q,a}\!\left(
      c(G)d^2+(r-2c(G))d\right).
    \label{eq:pairwise-time}
\end{equation}
In particular, $T^\star(G)=\Theta_{q,a}(d^2+(r-2)d)$ for every connected graph.
\end{corollary}

The law \eqref{eq:pairwise-time} is tight up to constants that depend only on $q$ and $a$. Its two terms have a simple meaning. Every component has to learn its first pair from scratch, which costs $d^2$, and each of the remaining $r-2c(G)$ primitives can be attached to a learned neighbor at cost $d$. A spanning-forest schedule attains this bound. It picks a spanning tree in every component, trains one edge of the tree first, and then trains every other tree edge after an adjacent one. For the lower bound, the costs of the first pairs of different components add because the control has unit mass. The $\Omega(rd)$ term comes from the potential $\sum_i\Psi_d(\pi_i)$ with $\Psi_d'(u)=u^{-2}(1-u)^{-2}$ and $\Psi_d(1/d)=0$. It grows at rate at most $2\cq d/(d-1)$ under every control, while each primitive has to contribute $\Psi_d(a)=\Theta_a(d)$ (\appref{app:proofs}{C}).

\section{General Verifiers}
\label{sec:effective-order}

The results of Section~\ref{sec:two-axes} use the product structure of equality tasks, in which every learned competence helps. In this section, we keep Assumption~\ref{ass:flow} and replace Assumption~\ref{ass:equality} by Assumption~\ref{ass:verifier} below, which allows an arbitrary function of the correctness of the primitives. Its expected reward has signed terms, and a learned primitive may then weaken or cancel the signal for the remaining ones. We define the order that remains after some primitives are learned and give a condition under which this order governs the learning time.

\subsection{Expected Reward and Effective Order}

As in Section~\ref{sec:model}, let $Z_1,\ldots,Z_h\in\{0,1\}$ be the correctness indicators of the primitives of a task, which are independent with means $\pi_1,\ldots,\pi_h$.

\begin{assumption}[General verifier]
\label{ass:verifier}
Given choices $I_1,\ldots,I_h$, the conditional expected reward of a task depends on them only through the correctness indicators,
\[
    \E[R\mid I_1,\ldots,I_h]=V(Z_1,\ldots,Z_h),
\]
for a function $V:\{0,1\}^h\to\R$, which we call the verifier.
\end{assumption}

Assumption~\ref{ass:verifier} holds whenever the verifier sees which steps are correct but not which wrong answer was chosen. It contains Assumption~\ref{ass:equality} as well as step-level and partial-credit rewards, which give feedback on intermediate steps \citep{lightman2023verify}. Every verifier has a unique multilinear expansion with monomial coefficients $v_A$,
\[
  \textstyle  V(z)=\sum_{A\subseteq[h]}v_A\prod_{i\in A}z_i.
\]

\begin{lemma}[Expected reward of a verifier]
\label{thm:boolean-spectrum}
Under Assumption~\ref{ass:verifier}, the expected reward of the task is
\begin{equation}
  \textstyle  J_V=\E[V(Z)]
    =\sum_{A\subseteq[h]}v_A
      \prod_{i\in A}\pi_i,
    \label{eq:boolean-substitution}
\end{equation}
and its gradient with respect to the logits of selector $i$ is
\begin{equation}
 \textstyle   \nabla_{\theta_i}J_V
    =\nabla_{\theta_i}\pi_i
      \sum\limits_{A\ni i}v_A
      \prod\limits_{i'\in A\setminus\{i\}}\pi_{i'}.
    \label{eq:boolean-gradient}
\end{equation}
\end{lemma}

The lemma uses only independence and holds for any differentiable parametrization of the means. For an equality task, the only nonzero coefficients are $v_\varnothing=1/q$ and $v_{[h]}=\cq$, and \eqref{eq:boolean-substitution} reduces to Lemma~\ref{lem:selector-reward}. For a general verifier, \eqref{eq:boolean-gradient} shows that the gradient of primitive $i$ collects all sets $A$ that contain $i$, each multiplied by the competences of the other primitives in $A$. Terms with unknown primitives are small, and terms of opposite sign may cancel. The following definition records the order of the smallest term that survives.

\begin{definition}[Effective order]
\label{def:effective-order}
Partition the primitives of a task into a set $O$ of learned primitives and a set $N$ of new ones. Substituting the learned competences $\pi_O=\bar\pi$ yields the reduced polynomial
\begin{equation}
    \textstyle J_{V,\bar\pi}(\pi_N)
    =\sum_{B\subseteq N}\beta_B(\bar\pi)
      \prod_{i\in B}\pi_i,
    \label{eq:effective-coefficient}
\end{equation}
with coefficients
\[
   \textstyle \beta_B(\bar\pi)=\sum\limits_{A:\,A\cap N=B}v_A\prod\limits_{i'\in A\cap O}\bar\pi_{i'}.
\]
The effective order $o_i^{\rm eff}$ of a new primitive $i$ is the smallest degree $|B|$ such that $i\in B$ and $\beta_B(\bar\pi)\ne0$, and $+\infty$ if there is no such $B$. For a stage $j$ of Definition~\ref{def:intrinsic-leap}, the reduced polynomial with $O=O_j$ and $N=N_j$ is the stage objective $F_j(\bar\pi,\pi_{N_j})$.
\end{definition}

The effective order is defined separately for each primitive, because one new primitive may have a low-order term while another appears only in higher-order terms. It is defined after substitution, because the coefficients of sets with the same unknown part add and may cancel. For $V(z_1,z_2)=z_1(1-z_2)$, for example, the coefficient of $\pi_1$ after substituting $\pi_2$ is $1-\pi_2$, which vanishes as primitive $2$ becomes competent. For an equality task with $\ell$ new primitives, the only nonconstant term of \eqref{eq:effective-coefficient} is the product of all new competences, and every new primitive has effective order $\ell$.

\subsection{Learning Time Without Cancellation}

We now relate the effective order to the learning time. Consider a stage $j$ that trains a task with verifier $V_j$ while its learned selectors stay competent, and let $F_j$ be its stage objective (Definition~\ref{def:effective-order}). As in direct training, symmetry gives the new selectors a common competence $\pi$, and the flow of Assumption~\ref{ass:flow} gives
\begin{equation}
    \textstyle\dot\pi
    =\frac{d}{d-1}\frac{\partial F_j}{\partial\pi_i}\pi^2(1-\pi)^2
    \label{eq:intuitive-stage-flow}
\end{equation}
for every new selector $i$. If every new selector has effective order $\ell$, then $\partial F_j/\partial\pi_i$ is of order $\pi^{\ell-1}$ near $\pi=0$, and integrating \eqref{eq:intuitive-stage-flow} from $\pi=1/d$ gives a hitting time of order $d^\ell$, provided that the normalized derivative $\pi^{1-\ell}\partial F_j/\partial\pi_i$ stays positive and bounded away from zero during the stage. The effective order can be smaller than the number $\ell_j$ of new selectors. The following condition excludes cancellation during the stage.

\begin{assumption}[No cancellation]
\label{ass:no-cancel}
Fix $0<a_0<a_1<1$. At stage $j$, which has $\ell_j\ge1$ new selectors, the learned selectors in $O_j$ keep competences in $[a_0,1]$, the stage objective $F_j$ is invariant under permutations of $N_j$, and there are $\leff_j\in\{1,\ldots,\ell_j\}$ and constants $\gamma_j>0$ and $K_j\ge1$, independent of $d$, such that
\begin{equation}
    \textstyle\gamma_j\le
    \pi^{1-\leff_j}\frac{\partial F_j}{\partial\pi_i}
      (\bar\pi,\pi\one_{N_j})
    \le K_j\gamma_j
    \label{eq:effective-derivative-condition}
\end{equation}
for all $i\in N_j$, $\bar\pi\in[a_0,1]^{O_j}$, and $0<\pi\le a_1$.
\end{assumption}

Assumption~\ref{ass:no-cancel} asks that the leading term in the new competences stay positive and that no learned primitive cancel it. For a verifier, inequality \eqref{eq:effective-derivative-condition} holds exactly when, for all learned competences in $[a_0,1]$, the coefficients of all terms of order below $\leff_j$ vanish and the normalized derivative, a polynomial in $\pi$ whose constant term is a positive multiple of the coefficient of order $\leff_j$, stays between $\gamma_j$ and $K_j\gamma_j$. The assumption holds for permutation-invariant stages of verifiers with nonnegative monomial coefficients, such as equality tasks and partial-credit verifiers, once the learned competences start in $[a_0,1]$, because competences then never decrease (\appref{app:signed-flow-certificates}{B.2}). It fails when a learned primitive can cancel the signal, as for $V(z_1,z_2)=z_1(1-z_2)$ above.

\begin{theorem}[Learning time for general verifiers]
\label{thm:leap-flow}
Under Assumptions~\ref{ass:flow}, \ref{ass:verifier}, and~\ref{ass:no-cancel}, let $d>1/a_1$. The common hitting time $T_j$ of the level $a_1$ by the new selectors of stage $j$ satisfies
\begin{equation}
    \textstyle\frac{\cq}{K_j\gamma_j}\,T_{\leff_j}(a_1)
    \le T_j
    \le\frac{\cq}{\gamma_j}\,T_{\leff_j}(a_1),
    \label{eq:stage-time}
\end{equation}
where $T_\ell$ is the direct-training time \eqref{eq:direct-time}. Thus \[T_j=\Theta_{a_1,\leff_j,K_j}(\gamma_j^{-1}d^{\leff_j}).\]
\end{theorem}

The learned selectors follow the full gradient without freezing. For an equality task, $\leff_j=\ell_j$, and Assumption~\ref{ass:no-cancel} holds with $\gamma_j=\cq a_0^{|O_j|}$ and $K_j=a_0^{-|O_j|}$, so a stage costs between $T_{\ell_j}(a_1)$ and $a_0^{-|O_j|}T_{\ell_j}(a_1)$. The proof of the theorem is in \appref{app:proofs}{C}.

Lemma~\ref{thm:boolean-spectrum} and Theorem~\ref{thm:leap-flow} describe what carries over from equality tasks to general verifiers. Under Assumption~\ref{ass:no-cancel}, the time of a stage is governed by its effective order rather than by its number of new primitives, and summing over stages bounds the time of a schedule. The lower bound over all controls and the pairwise law are proved for equality tasks (Theorem~\ref{thm:intrinsic-core} and Corollary~\ref{cor:pairwise-staircase}). 

The matched-outcome paradox, however, is not specific to equality tasks. A task of order two whose verifier succeeds with probability $1/q+\cq(z_1+z_2)/2$ has, at uniform initialization, the same limits of the three outcome statistics as an equality task. Its two primitives have effective order one, and Assumption~\ref{ass:no-cancel} holds with $\leff_j=1$, $\gamma_j=\cq/2$, and $K_j=1$. It is therefore learned in time $2T_1(a_1)=\Theta(d)$, whereas an equality task of order two needs $T_2(a_1)=\Theta(d^2)$.

\section{Experiments}
\label{sec:experiments}

The theory above describes the population flow of Assumption~\ref{ass:flow}. We test it with finite-batch REINFORCE in the selector model and find that the simulations follow the flow without fitted parameters. Tasks of different order share their outcome statistics but not their learning time, schedules that lower the reward-leap order save the predicted amount of time, and the gap between outcome statistics and learning time persists for verifiers with partial credit, for a group-mean baseline, and for a one-layer Transformer. \appref{app:empirical-protocol}{A} gives the protocols and the individual results.

\subsection{Equality Tasks}

\paragraph{Setup.}
Rewards follow the conditional reward rule of Section~\ref{sec:model} with $q=3$. Training starts from uniform initialization and uses the REINFORCE estimator $\widehat g$ with the constant baseline $1/q$, which is unbiased for the population gradient. Minibatches of 4,096 episodes let the stochastic gradient follow the flow, and we measure time in its units, the learning rate $\eta=2$ times the number of steps. A run ends when every competence reaches $0.5$. For each cell, we report the Kaplan--Meier median over 40 runs and compare it with the prediction of the flow, which has no free parameter. Before training, a separate stream of episodes measures the three outcome statistics and the signal-to-noise ratio of the gradient,
\[
 \mathrm{SNR}=\norm{\E[\widehat g]}\big/\sqrt{\operatorname{tr}\operatorname{Cov}(\widehat g)}.
\]

This stream shows the matched-outcome paradox in finite samples (\figsixref). For orders two to four and $d$ from 8 to 16, the three outcome statistics vary by about $0.01$ across cells and stay within about $10^{-3}$ of their exact values, while the gradient SNR at initialization falls by three orders of magnitude. When the order rises from two to four, the SNR falls almost exactly by the factor $d^2$ by which the gradient term $\cq d^{-h}$ shrinks.

\begin{figure}[t!]
\centering
\includegraphics[width=0.99\columnwidth]{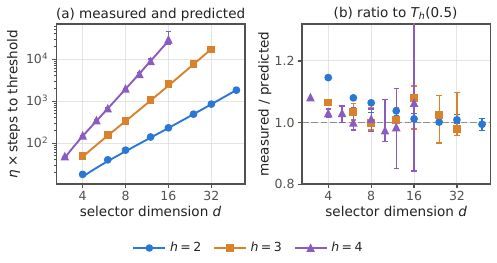}
\caption{Direct training follows the population flow. (a) Median time to the threshold (markers) and the prediction $T_h(0.5)$ of Theorem~\ref{thm:direct-flow} (lines). (b) Their ratio. Bars are $95\%$ bootstrap intervals.}
\label{fig:selector-direct}
\end{figure}

The learning time follows the flow rather than the outcome statistics (Figure~\ref{fig:selector-direct}). For every order, the median time grows as $d^h$ and lies within $9\%$ of the prediction $T_h(0.5)$ of Theorem~\ref{thm:direct-flow}. The only exception is the smallest cell, where a single step already takes $13\%$ of the predicted time.

\begin{figure}[t!]
    \centering
    \includegraphics[width=0.99\columnwidth]{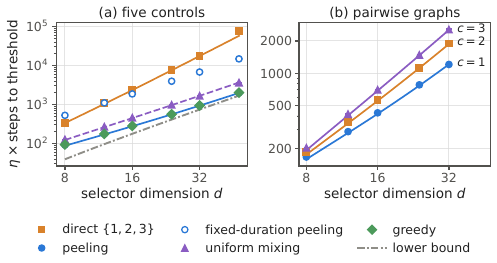}
\caption{Schedules. (a) The family of Example~\ref{ex:running} under five controls, with flow predictions (lines) and the lower bound of Theorem~\ref{thm:intrinsic-core} (dash-dotted). (b) Pairwise graphs on six primitives with $c$ connected components.}
    \label{fig:selector-schedules}
\end{figure}

Schedules change this cost as Theorem~\ref{thm:intrinsic-core} predicts (Figure~\ref{fig:selector-schedules}a). On the family of Example~\ref{ex:running}, direct training of $\{1,2,3\}$ needs time of order $d^3$, while peeling, uniform mixing, and a greedy control all need time of order $d^2$. At $d=32$, direct training is $19$ times slower than peeling, as the flow predicts. No run of any control ends below the lower bound of the theorem, and peeling and uniform mixing stay within $6\%$ of their flow predictions. For pairwise graphs on six primitives, the time grows with the number of connected components, as Corollary~\ref{cor:pairwise-staircase} predicts, and stays within $6\%$ of the flow (Figure~\ref{fig:selector-schedules}b).

\subsection{Beyond Equality Tasks}

\begin{figure}[t]
    \centering
    \includegraphics[width=0.99\columnwidth]{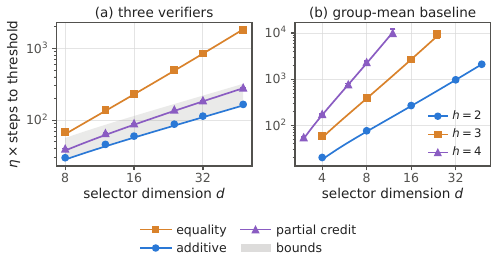}
\caption{Beyond equality tasks. (a) One task of order two under three verifiers, with flow predictions (lines) and the bounds of Theorem~\ref{thm:leap-flow} (shaded). (b) Group-mean baseline with groups of eight. Lines are $\tfrac87T_h(0.5)$.}
    \label{fig:selector-extensions}
\end{figure}
\begin{figure}[t]
\centering
\includegraphics[width=0.99\columnwidth]{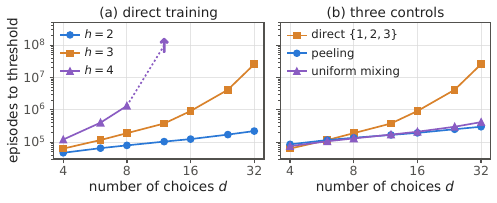}
\caption{A Transformer policy. (a) Direct training of order $h$. (b) The family of Example~\ref{ex:running}. Markers are medians over 20 seeds, and the arrow marks a median beyond the budget.}
\label{fig:smallnet}
\end{figure}

Figure~\ref{fig:selector-extensions}a trains one task of order two under three verifiers whose outcome statistics have the same limits at initialization. In all three, the chance of success is $1/q$ when both primitives are wrong and one when both are right. With one correct primitive, it stays at $1/q$ for the equality verifier, rises halfway for the additive verifier of Section~\ref{sec:effective-order}, and a quarter of the way for a partial-credit verifier. The equality task needs time of order $d^2$, while the other two have effective order one and need time of order $d$, as Theorem~\ref{thm:leap-flow} predicts. The additive verifier stays within $7\%$ of its prediction, and the partial-credit verifier stays within the bounds of the theorem.

Group-relative estimators subtract the mean reward of a group and receive no gradient from a group whose rewards are all equal. Figure~\ref{fig:selector-extensions}b repeats direct training with groups of eight episodes and this baseline, whose expected update is $7/8$ of the population gradient. Although about $96\%$ of the groups are mixed at initialization for every order, the time again grows as $d^h$ and stays within $12\%$ of the rescaled prediction.

\subsection{Beyond the Selector Model}
\label{sec:transformer}

We also train a one-layer Transformer from scratch with REINFORCE, a group-mean baseline, and Adam (\appref{app:transformer}{A.4}). It shares its layers across primitives and answers each one through a common output layer with $d$ choices. At $d=32$, tasks of order two and three start with success rates $33.40\%$ and $33.34\%$, yet direct training of the task of order three takes $116$ times as many episodes (Figure~\ref{fig:smallnet}a). On the family of Example~\ref{ex:running}, peeling and uniform mixing remove most of this cost, and the advantage of peeling grows from a factor of $1.4$ at $d=8$ to $85$ at $d=32$ (Figure~\ref{fig:smallnet}b).

\section{Discussion}
\label{sec:conclusion}

\paragraph{Conclusion.} We studied how outcome statistics relate to policy-gradient learning time. In the selector model, the three outcome statistics converge to limits independent of task order $h$, while population gradient flow takes time $\Theta(d^h)$. Task ordering reduces learning time by reducing the number of unknown primitives per stage. For equality tasks, the reward-leap order gives the optimal exponent over all adaptive unit-mass controls. For pairwise task graphs without isolated vertices, the optimal time is $\Theta(c(G)d^2+(r-2c(G))d)$. For general verifiers, under a no-cancellation condition, stage learning time is governed by effective order. Finite-batch REINFORCE simulations match these predictions without fitted parameters, and a one-layer Transformer trained from scratch shows the same behavior.

\paragraph{Limitations and Future Directions.} The sharp scheduling guarantees hold for equality tasks in a symmetric selector model, while the extension to general verifiers requires a no-cancellation condition and lacks a matching minimax lower bound. Our finite-batch experiments cover a limited set of verifiers and a one-layer Transformer with shared representations; broader architectures and tasks remain to be studied. Future directions include establishing matching minimax lower bounds for general verifiers and shared representations, and relating effective order to the sample complexity of REINFORCE through finite-sample analysis.

\bibliography{references}

\begin{thebibliography}{79}
\providecommand{\natexlab}[1]{#1}
\providecommand{\url}[1]{\texttt{#1}}
\expandafter\ifx\csname urlstyle\endcsname\relax
  \providecommand{\doi}[1]{doi: #1}\else
  \providecommand{\doi}{doi: \begingroup \urlstyle{rm}\Url}\fi

\bibitem[Abbe et~al.(2022)Abbe, Boix~Adser{\`a}, and
  Misiakiewicz]{abbe2022merged}
Emmanuel Abbe, Enric Boix~Adser{\`a}, and Theodor Misiakiewicz.
\newblock The merged-staircase property: A necessary and nearly sufficient
  condition for {SGD} learning of sparse functions on two-layer neural
  networks.
\newblock In \emph{Proceedings of the 35th Conference on Learning Theory
  (COLT)}, 2022.
\newblock URL \url{https://proceedings.mlr.press/v178/abbe22a.html}.

\bibitem[Abbe et~al.(2023{\natexlab{a}})Abbe, Boix~Adser{\`a}, and
  Misiakiewicz]{abbe2023leap}
Emmanuel Abbe, Enric Boix~Adser{\`a}, and Theodor Misiakiewicz.
\newblock {SGD} learning on neural networks: Leap complexity and
  saddle-to-saddle dynamics.
\newblock In \emph{Proceedings of the 36th Conference on Learning Theory
  (COLT)}, 2023{\natexlab{a}}.
\newblock URL \url{https://proceedings.mlr.press/v195/abbe23a.html}.

\bibitem[Abbe et~al.(2023{\natexlab{b}})Abbe, Cornacchia, and
  Lotfi]{abbe2023curriculum}
Emmanuel Abbe, Elisabetta Cornacchia, and Aryo Lotfi.
\newblock Provable advantage of curriculum learning on parity targets with
  mixed inputs.
\newblock In \emph{Advances in Neural Information Processing Systems
  (NeurIPS)}, 2023{\natexlab{b}}.
\newblock URL \url{https://openreview.net/forum?id=9Ihu0VBOTq}.

\bibitem[Agarwal et~al.(2021)Agarwal, Kakade, Lee, and
  Mahajan]{agarwal2021policy}
Alekh Agarwal, Sham~M. Kakade, Jason~D. Lee, and Gaurav Mahajan.
\newblock On the theory of policy gradient methods: Optimality, approximation,
  and distribution shift.
\newblock \emph{Journal of Machine Learning Research (JMLR)}, 2021.
\newblock URL \url{https://jmlr.org/papers/v22/19-736.html}.

\bibitem[Andrychowicz et~al.(2017)Andrychowicz, Wolski, Ray, Schneider, Fong,
  Welinder, McGrew, Tobin, Abbeel, and Zaremba]{andrychowicz2017her}
Marcin Andrychowicz, Filip Wolski, Alex Ray, Jonas Schneider, Rachel Fong,
  Peter Welinder, Bob McGrew, Josh Tobin, Pieter Abbeel, and Wojciech Zaremba.
\newblock Hindsight experience replay.
\newblock In \emph{Advances in Neural Information Processing Systems
  (NeurIPS)}, 2017.
\newblock URL \url{https://arxiv.org/abs/1707.01495}.

\bibitem[Baldock et~al.(2021)Baldock, Maennel, and
  Neyshabur]{baldock2021difficulty}
Robert J.~N. Baldock, Hartmut Maennel, and Behnam Neyshabur.
\newblock Deep learning through the lens of example difficulty.
\newblock In \emph{Advances in Neural Information Processing Systems
  (NeurIPS)}, 2021.
\newblock URL \url{https://openreview.net/forum?id=WWRBHhH158K}.

\bibitem[Barzilai et~al.(2026)Barzilai, Wolf, and
  Basri]{barzilai2026compositional}
Daniel Barzilai, Yotam Wolf, and Ronen Basri.
\newblock When is compositional reasoning learnable from verifiable rewards?,
  2026.
\newblock URL \url{https://arxiv.org/abs/2602.07992}.

\bibitem[Bellemare et~al.(2016)Bellemare, Srinivasan, Ostrovski, Schaul,
  Saxton, and Munos]{bellemare2016counts}
Marc~G. Bellemare, Sriram Srinivasan, Georg Ostrovski, Tom Schaul, David
  Saxton, and R{\'e}mi Munos.
\newblock Unifying count-based exploration and intrinsic motivation.
\newblock In \emph{Advances in Neural Information Processing Systems
  (NeurIPS)}, 2016.
\newblock URL \url{https://arxiv.org/abs/1606.01868}.

\bibitem[Bengio et~al.(2009)Bengio, Louradour, Collobert, and
  Weston]{bengio2009curriculum}
Yoshua Bengio, J{\'e}r{\^o}me Louradour, Ronan Collobert, and Jason Weston.
\newblock Curriculum learning.
\newblock In \emph{Proceedings of the 26th Annual International Conference on
  Machine Learning (ICML)}, 2009.
\newblock URL \url{https://dblp.org/rec/conf/icml/BengioLCW09}.

\bibitem[Blum et~al.(1994)Blum, Furst, Jackson, Kearns, Mansour, and
  Rudich]{blum1994weakly}
Avrim Blum, Merrick~L. Furst, Jeffrey~C. Jackson, Michael~J. Kearns, Yishay
  Mansour, and Steven Rudich.
\newblock Weakly learning {DNF} and characterizing statistical query learning
  using fourier analysis.
\newblock In \emph{Proceedings of the Twenty-Sixth Annual ACM Symposium on
  Theory of Computing (STOC)}, 1994.
\newblock URL \url{https://dblp.org/rec/conf/stoc/BlumFJKMR94}.

\bibitem[Blum et~al.(2003)Blum, Kalai, and Wasserman]{blum2003noise}
Avrim Blum, Adam Kalai, and Hal Wasserman.
\newblock Noise-tolerant learning, the parity problem, and the statistical
  query model.
\newblock \emph{Journal of the ACM (JACM)}, 2003.
\newblock URL \url{https://www.microsoft.com/en-us/research/?p=327548}.

\bibitem[Brown et~al.(2020)Brown, Mann, Ryder, Subbiah, Kaplan, Dhariwal,
  Neelakantan, Shyam, Sastry, Askell, Agarwal, Herbert-Voss, Krueger, Henighan,
  Child, Ramesh, Ziegler, Wu, Winter, Hesse, Chen, Sigler, Litwin, Gray, Chess,
  Clark, Berner, McCandlish, Radford, Sutskever, and
  Amodei]{brown2020languagemodelsfewshotlearners}
Tom~B. Brown, Benjamin Mann, Nick Ryder, Melanie Subbiah, Jared Kaplan,
  Prafulla Dhariwal, Arvind Neelakantan, Pranav Shyam, Girish Sastry, Amanda
  Askell, Sandhini Agarwal, Ariel Herbert-Voss, Gretchen Krueger, Tom Henighan,
  Rewon Child, Aditya Ramesh, Daniel~M. Ziegler, Jeffrey Wu, Clemens Winter,
  Christopher Hesse, Mark Chen, Eric Sigler, Mateusz Litwin, Scott Gray,
  Benjamin Chess, Jack Clark, Christopher Berner, Sam McCandlish, Alec Radford,
  Ilya Sutskever, and Dario Amodei.
\newblock Language models are few-shot learners.
\newblock In \emph{Advances in Neural Information Processing Systems
  (NeurIPS)}, 2020.
\newblock URL \url{https://arxiv.org/abs/2005.14165}.

\bibitem[Burda et~al.(2019)Burda, Edwards, Storkey, and Klimov]{burda2018rnd}
Yuri Burda, Harrison Edwards, Amos Storkey, and Oleg Klimov.
\newblock Exploration by random network distillation.
\newblock In \emph{International Conference on Learning Representations}, 2019.
\newblock URL \url{https://openreview.net/forum?id=H1lJJnR5Ym}.

\bibitem[Chen et~al.(2024)Chen, Li, and Lin]{chen2024randominit}
Guhan Chen, Yicheng Li, and Qian Lin.
\newblock On the impacts of the random initialization in the neural tangent
  kernel theory.
\newblock In \emph{Advances in Neural Information Processing Systems
  (NeurIPS)}, 2024.
\newblock URL \url{https://openreview.net/forum?id=ni3Ud2BV3G}.

\bibitem[Chen et~al.(2026{\natexlab{a}})Chen, Li, Rao, Wang, Tian, Xie, Meng,
  Yuan, Wei, Liu, and Yu]{chen2026cordcoupledrolloutsblind}
Guhan Chen, Bohan Li, Jun Rao, Hejin Wang, Songtao Tian, Yexin Xie, Xiaojun
  Meng, Peng Yuan, Jiansheng Wei, Xuebo Liu, and Zixiong Yu.
\newblock Cord: Coupled rollouts fill the blind spot of on-policy distillation,
  2026{\natexlab{a}}.
\newblock URL \url{https://arxiv.org/abs/2611.07959}.

\bibitem[Chen et~al.(2026{\natexlab{b}})Chen, Tian, Li, Wang, Xie, and
  Yu]{chen-etal-2026-diag}
Guhan Chen, Songtao Tian, Bohan Li, Hejin Wang, Ye-Xin Xie, and Zixiong Yu.
\newblock {DIAG}: Diagnostic iterative alignment and generation for
  data-efficient mathematical preference distillation.
\newblock In \emph{Findings of the Association for Computational Linguistics:
  EMNLP 2026}, 2026{\natexlab{b}}.
\newblock URL \url{https://aclanthology.org/2026.findings-emnlp.1104/}.

\bibitem[Cobbe et~al.(2021)Cobbe, Kosaraju, Bavarian, Chen, Jun, Kaiser,
  Plappert, Tworek, Hilton, Nakano, Hesse, and Schulman]{cobbe2021verifiers}
Karl Cobbe, Vineet Kosaraju, Mohammad Bavarian, Mark Chen, Heewoo Jun, Lukasz
  Kaiser, Matthias Plappert, Jerry Tworek, Jacob Hilton, Reiichiro Nakano,
  Christopher Hesse, and John Schulman.
\newblock Training verifiers to solve math word problems, 2021.
\newblock URL \url{https://arxiv.org/abs/2110.14168}.

\bibitem[Cornacchia and Mossel(2023)]{cornacchia2023parities}
Elisabetta Cornacchia and Elchanan Mossel.
\newblock A mathematical model for curriculum learning for parities.
\newblock In \emph{Proceedings of the 40th International Conference on Machine
  Learning (ICML)}, 2023.
\newblock URL \url{https://proceedings.mlr.press/v202/cornacchia23a.html}.

\bibitem[Daniely and Malach(2020)]{daniely2020parities}
Amit Daniely and Eran Malach.
\newblock Learning parities with neural networks.
\newblock In \emph{Advances in Neural Information Processing Systems
  (NeurIPS)}, 2020.
\newblock URL \url{https://arxiv.org/abs/2002.07400}.

\bibitem[Deng et~al.(2026)Deng, Jiao, Liu, Rao, and Zhang]{deng2026rearl}
Hexuan Deng, Wenxiang Jiao, Xuebo Liu, Jun Rao, and Min Zhang.
\newblock {REA}-{RL}: Reflection-aware online reinforcement learning for
  efficient reasoning.
\newblock In \emph{International Conference on Learning Representations
  (ICLR)}, 2026.
\newblock URL \url{https://openreview.net/forum?id=E6keG5QDct}.

\bibitem[Du et~al.(2023)Du, Huang, and Sun]{du2023multitask}
Yihan Du, Longbo Huang, and Wen Sun.
\newblock Multi-task representation learning for pure exploration in linear
  bandits.
\newblock In \emph{Proceedings of the 40th International Conference on Machine
  Learning (ICML)}, 2023.
\newblock URL \url{https://proceedings.mlr.press/v202/du23b.html}.

\bibitem[Feldman(2017)]{feldman2017characterization}
Vitaly Feldman.
\newblock A general characterization of the statistical query complexity.
\newblock In \emph{Proceedings of the 2017 Conference on Learning Theory
  (COLT)}, 2017.
\newblock URL \url{https://arxiv.org/abs/1608.02198}.

\bibitem[Graves et~al.(2017)Graves, Bellemare, Menick, Munos, and
  Kavukcuoglu]{graves2017automated}
Alex Graves, Marc~G. Bellemare, Jacob Menick, R{\'e}mi Munos, and Koray
  Kavukcuoglu.
\newblock Automated curriculum learning for neural networks.
\newblock In \emph{Proceedings of the 34th International Conference on Machine
  Learning (ICML)}, 2017.
\newblock URL \url{https://proceedings.mlr.press/v70/graves17a.html}.

\bibitem[Hao et~al.(2026{\natexlab{a}})Hao, Wang, Liu, Luo, Yu, Dong, Lin,
  Wang, and Chen]{hao-etal-2026-rethinking}
Zhezheng Hao, Hong Wang, Haoyang Liu, Jian Luo, Jiarui Yu, Hande Dong, Qiang
  Lin, Can Wang, and Jiawei Chen.
\newblock Rethinking entropy interventions in {RLVR}: An entropy change
  perspective.
\newblock In \emph{Proceedings of the 64th Annual Meeting of the Association
  for Computational Linguistics (ACL)}, 2026{\natexlab{a}}.
\newblock URL \url{https://aclanthology.org/2026.acl-long.1436/}.

\bibitem[Hao et~al.(2026{\natexlab{b}})Hao, Yang, Xia, Yu, Liu, Wei, Dong,
  Wang, Lin, Wang, Dong, and
  Chen]{hao2026learninginteractionexperiencelocalized}
Zhezheng Hao, Yongkang Yang, Xilin Xia, Jiarui Yu, Yi~Liu, Fanjunduo Wei,
  Peijie Dong, Tianfu Wang, Qiang Lin, Can Wang, Hande Dong, and Jiawei Chen.
\newblock Learning from interaction experience via localized context
  distillation, 2026{\natexlab{b}}.
\newblock URL \url{https://arxiv.org/abs/2610.21427}.

\bibitem[Huang et~al.(2026)Huang, Wen, Chi, Wei, Singh, Liang, and
  Chen]{huang2026implicit}
Yu~Huang, Zixin Wen, Yuejie Chi, Yuting Wei, Aarti Singh, Yingbin Liang, and
  Yuxin Chen.
\newblock On the emergence of implicit curriculum in {RLVR} learning dynamics.
\newblock In \emph{Proceedings of the 43rd International Conference on Machine
  Learning (ICML)}, 2026.
\newblock URL \url{https://openreview.net/forum?id=KxYCE98u1d}.

\bibitem[Hung et~al.(2026)Hung, Liu, Lo, and Chen]{drama2026}
Yi-Hsin Hung, Fangfu Liu, Shao-Yuan Lo, and Chu-Song Chen.
\newblock {DRAMA}: Dissecting attention redundancy for accelerating multimodal
  diffusion large language models.
\newblock In \emph{Advances in Neural Information Processing Systems
  (NeurIPS)}, 2026.
\newblock URL \url{https://openreview.net/forum?id=nAlvbSXW7z}.

\bibitem[Jiang et~al.(2025)Jiang, Feng, Quan, Hao, Zhang, Liu, and
  Wang]{jiang2025vcrlvariancebasedcurriculumreinforcement}
Guochao Jiang, Wenfeng Feng, Guofeng Quan, Chuzhan Hao, Yuewei Zhang, Guohua
  Liu, and Hao Wang.
\newblock {VCRL}: Variance-based curriculum reinforcement learning for large
  language models, 2025.
\newblock URL \url{https://arxiv.org/abs/2509.19803}.

\bibitem[Jiang et~al.(2026)Jiang, Han, Li, Wang, Jiang, Meng, Wei, Liang, and
  Xiao]{jiang2026difficulty}
Zishang Jiang, Jinyi Han, Tingyun Li, Xinyi Wang, Sihang Jiang, Xiaojun Meng,
  Jiansheng Wei, Jiaqing Liang, and Yanghua Xiao.
\newblock Difficulty is not enough: Curriculum learning for {LLMs} fine-tuning
  must consider utility.
\newblock In \emph{Proceedings of the AAAI Conference on Artificial
  Intelligence (AAAI)}, 2026.
\newblock URL \url{https://ojs.aaai.org/index.php/AAAI/article/view/40400}.

\bibitem[Jin et~al.(2026)Jin, Li, Chen, and Li]{Jin2026StudentLearns}
Bo~Jin, Timin Li, Guhan Chen, and Dongmei Li.
\newblock What the student learns in knowledge distillation: A subspace view
  and evidence on convolutional recurrent network.
\newblock In \emph{2026 IEEE International Conference on Acoustics, Speech, and
  Signal Processing (ICASSP)}, 2026.
\newblock URL \url{https://ieeexplore.ieee.org/document/11460463}.

\bibitem[Kearns(1998)]{kearns1998sq}
Michael~J. Kearns.
\newblock Efficient noise-tolerant learning from statistical queries.
\newblock \emph{Journal of the ACM (JACM)}, 1998.
\newblock URL \url{https://doi.org/10.1145/293347.293351}.

\bibitem[Kirschner et~al.(2020)Kirschner, Lattimore, and
  Krause]{kirschner2020partial}
Johannes Kirschner, Tor Lattimore, and Andreas Krause.
\newblock Information directed sampling for linear partial monitoring.
\newblock In \emph{Proceedings of the 33rd Conference on Learning Theory
  (COLT)}, 2020.
\newblock URL \url{https://proceedings.mlr.press/v125/kirschner20a.html}.

\bibitem[Lalor et~al.(2016)Lalor, Wu, and Yu]{lalor2016irt}
John~P. Lalor, Hao Wu, and Hong Yu.
\newblock Building an evaluation scale using item response theory.
\newblock In \emph{Proceedings of the 2016 Conference on Empirical Methods in
  Natural Language Processing}, 2016.
\newblock URL \url{https://aclanthology.org/D16-1062/}.

\bibitem[Lei et~al.(2024)Lei, Cheng, Lyu, Hu, Tan, Liu, Xiong, Jin, Li, and
  Zhao]{lei-etal-2024-uni}
Songju Lei, Xize Cheng, Mengjiao Lyu, Jianqiao Hu, Jintao Tan, Runlin Liu,
  Lingyu Xiong, Tao Jin, Xiandong Li, and Zhou Zhao.
\newblock Uni-dubbing: Zero-shot speech synthesis from visual articulation.
\newblock In \emph{Proceedings of the 62nd Annual Meeting of the Association
  for Computational Linguistics (ACL)}, 2024.
\newblock URL \url{https://aclanthology.org/2024.acl-long.543/}.

\bibitem[Li et~al.(2025)Li, Hu, Shao, Shen, and Nie]{li2025lionfsfastslow}
Wei Li, Bing Hu, Rui Shao, Leyang Shen, and Liqiang Nie.
\newblock Lion-fs: Fast \& slow video-language thinker as online video
  assistant.
\newblock In \emph{Proceedings of the IEEE/CVF Conference on Computer Vision
  and Pattern Recognition (CVPR)}, 2025.
\newblock URL \url{https://doi.org/10.1109/CVPR52734.2025.00308}.

\bibitem[Li et~al.(2024)Li, Yu, Chen, and Lin]{li2024eigenvalue}
Yicheng Li, Zixiong Yu, Guhan Chen, and Qian Lin.
\newblock On the eigenvalue decay rates of a class of neural-network related
  kernel functions defined on general domains.
\newblock \emph{Journal of Machine Learning Research (JMLR)}, 2024.
\newblock URL \url{https://jmlr.org/papers/v25/23-0866.html}.

\bibitem[Lightman et~al.(2024)Lightman, Kosaraju, Burda, Edwards, Baker, Lee,
  Leike, Schulman, Sutskever, and Cobbe]{lightman2023verify}
Hunter Lightman, Vineet Kosaraju, Yuri Burda, Harrison Edwards, Bowen Baker,
  Teddy Lee, Jan Leike, John Schulman, Ilya Sutskever, and Karl Cobbe.
\newblock Let's verify step by step.
\newblock In \emph{The Twelfth International Conference on Learning
  Representations}, 2024.
\newblock URL \url{https://openreview.net/forum?id=v8L0pN6EOi}.

\bibitem[Liu et~al.(2026{\natexlab{a}})Liu, Zhao, Kong, Shen, Dong, Yang, Cui,
  Tang, Yuan, Niu, Zhang, Lin, Liu, Wang, and
  Huang]{liu2026robotthinkresourceawarereasoning}
Jun Liu, Pu~Zhao, Zhenglun Kong, Xuan Shen, Peiyan Dong, Fan Yang, Lin Cui, Hao
  Tang, Geng Yuan, Wei Niu, Wenbin Zhang, Xue Lin, Gaowen Liu, Yanzhi Wang, and
  Dong Huang.
\newblock When should a robot think? resource-aware reasoning via reinforcement
  learning for embodied robotic decision-making, 2026{\natexlab{a}}.
\newblock URL \url{https://arxiv.org/abs/2603.16673}.

\bibitem[Liu et~al.(2026{\natexlab{b}})Liu, Zhao, Kong, Zhang, Yang, Dong,
  Yang, Fan, Li, Tang, Yuan, Niu, Nanjekye, Lin, Huang, and
  Wang]{liu-etal-2026-rcr}
Jun Liu, Pu~Zhao, Zhenglun Kong, Wenbin Zhang, Fan Yang, Peiyan Dong, Changdi
  Yang, Wuzhe Fan, Tianqin Li, Hao Tang, Geng Yuan, Wei Niu, Joannah Nanjekye,
  Xue Lin, Dong Huang, and Yanzhi Wang.
\newblock {RCR}-router:role-conditioned context routing for resource-efficient
  multi-agent {LLM} systems.
\newblock In \emph{Findings of the Association for Computational Linguistics:
  EMNLP 2026}, 2026{\natexlab{b}}.
\newblock URL \url{https://aclanthology.org/2026.findings-emnlp.425/}.

\bibitem[Liu et~al.(2024)Liu, Liu, Lian, Cheng, Rao, Yu, Deng, and
  Zhang]{liu-etal-2024-curriculum}
Liangxin Liu, Xuebo Liu, Lian Lian, Shengjun Cheng, Jun Rao, Tengfei Yu, Hexuan
  Deng, and Min Zhang.
\newblock Curriculum consistency learning for conditional sentence generation.
\newblock In \emph{Proceedings of the 2024 Conference on Empirical Methods in
  Natural Language Processing (EMNLP)}, 2024.
\newblock URL \url{https://aclanthology.org/2024.emnlp-main.768/}.

\bibitem[Liu et~al.(2026{\natexlab{c}})Liu, Li, Cheng, Yu, He, and
  Tresp]{liu2026llmsqft}
Tong Liu, Bohan Li, Gongrui Cheng, Zixiong Yu, Yulan He, and Volker Tresp.
\newblock Llms can tackle high energy theoretical physics, yet gaps remain:
  Part i, quantum field theory, 2026{\natexlab{c}}.
\newblock URL \url{https://arxiv.org/abs/2610.33134}.

\bibitem[Liu et~al.(2026{\natexlab{d}})Liu, Hao, Chen, Wang, Hou, Ding, Yang,
  Ji, Xia, and Liu]{liu2026metacognitivememorypolicyoptimization}
Ziyan Liu, Zhezheng Hao, Yeqiu Chen, Hong Wang, JingRen Hou, Ruiyi Ding,
  Yongkang Yang, Wence Ji, Wei Xia, and Feng Liu.
\newblock Meta-cognitive memory policy optimization for long-horizon {LLM}
  agents.
\newblock In \emph{Advances in Neural Information Processing Systems
  (NeurIPS)}, 2026{\natexlab{d}}.
\newblock URL \url{https://openreview.net/forum?id=26CTl3jZo9}.

\bibitem[McCandlish et~al.(2018)McCandlish, Kaplan, Amodei, and
  Team]{mccandlish2018large}
Sam McCandlish, Jared Kaplan, Dario Amodei, and OpenAI~Dota Team.
\newblock An empirical model of large-batch training, 2018.
\newblock URL \url{https://arxiv.org/abs/1812.06162}.

\bibitem[Moradipari et~al.(2022)Moradipari, Turan, Abbasi-Yadkori, Alizadeh,
  and Ghavamzadeh]{moradipari2022feature}
Ahmadreza Moradipari, Berkay Turan, Yasin Abbasi-Yadkori, Mahnoosh Alizadeh,
  and Mohammad Ghavamzadeh.
\newblock Feature and parameter selection in stochastic linear bandits.
\newblock In \emph{Proceedings of the 39th International Conference on Machine
  Learning (ICML)}, 2022.
\newblock URL \url{https://arxiv.org/abs/2106.05378}.

\bibitem[Mossel et~al.(2004)Mossel, O'Donnell, and Servedio]{mossel2004juntas}
Elchanan Mossel, Ryan O'Donnell, and Rocco~A. Servedio.
\newblock Learning functions of $k$ relevant variables.
\newblock \emph{Journal of Computer and System Sciences (JCSS)}, 2004.
\newblock URL \url{https://doi.org/10.1016/j.jcss.2004.04.002}.

\bibitem[Ng et~al.(1999)Ng, Harada, and Russell]{ng1999shaping}
Andrew~Y. Ng, Daishi Harada, and Stuart Russell.
\newblock Policy invariance under reward transformations: Theory and
  application to reward shaping.
\newblock In \emph{Proceedings of the 16th International Conference on Machine
  Learning (ICML)}, 1999.
\newblock URL \url{https://dblp.org/rec/conf/icml/NgHR99}.

\bibitem[Pathak et~al.(2017)Pathak, Agrawal, Efros, and
  Darrell]{pathak2017curiosity}
Deepak Pathak, Pulkit Agrawal, Alexei~A. Efros, and Trevor Darrell.
\newblock Curiosity-driven exploration by self-supervised prediction.
\newblock In \emph{Proceedings of the 34th International Conference on Machine
  Learning (ICML)}, 2017.
\newblock URL \url{https://proceedings.mlr.press/v70/pathak17a.html}.

\bibitem[Qi et~al.(2023)Qi, Cao, Rao, Wang, Xiao, and
  Wang]{QI2023Whatisthelimitation}
Shuhan Qi, Zhengying Cao, Jun Rao, Lei Wang, Jing Xiao, and Xuan Wang.
\newblock What is the limitation of multimodal llms? a deeper look into
  multimodal llms through prompt probing.
\newblock \emph{Information Processing \& Management (IP\&M)}, 2023.
\newblock URL
  \url{https://www.sciencedirect.com/science/article/pii/S0306457323002479}.

\bibitem[Rajaraman et~al.(2026)Rajaraman, Huang, Dudik, Schapire, Foster, and
  Krishnamurthy]{rajaraman2026learningreasoncurriculumii}
Nived Rajaraman, Audrey Huang, Miroslav Dudik, Robert Schapire, Dylan Foster,
  and Akshay Krishnamurthy.
\newblock Learning to reason with curriculum ii: Compositional generalization,
  2026.
\newblock URL \url{https://arxiv.org/abs/2606.27721}.

\bibitem[Ran-Milo et~al.(2026)Ran-Milo, Alexander, Mendel, and
  Cohen]{ranmilo2026outcome}
Yuval Ran-Milo, Yotam Alexander, Shahar Mendel, and Nadav Cohen.
\newblock Outcome-based {RL} provably leads transformers to reason, but only
  with the right data.
\newblock In \emph{Advances in Neural Information Processing Systems
  (NeurIPS)}, 2026.
\newblock URL \url{https://openreview.net/forum?id=ctcKsexBkZ}.

\bibitem[Rao et~al.(2025)Rao, Liu, Yan, Shen, Mo, Dong, Yan, Wang, Lin, Meng,
  Yu, Deng, Wei, Wang, and Zhang]{rao2025data}
Jun Rao, Xuebo Liu, Haotian Yan, Junjie Shen, Haosi Mo, Yanghaopeng Dong, Zihao
  Yan, Ziyi Wang, Zepeng Lin, Xiaojun Meng, Zixiong Yu, Liqun Deng, Jiansheng
  Wei, Yunhe Wang, and Min Zhang.
\newblock A data-centric perspective on the lifecycle of large language models,
  2025.
\newblock URL \url{https://doi.org/10.36227/techrxiv.176620610.03288677/v1}.

\bibitem[Rao et~al.(2026{\natexlab{a}})Rao, Liu, Deng, Lin, Yu, Wei, Meng, and
  Zhang]{rao-etal-2026-dynamic}
Jun Rao, Xuebo Liu, Hexuan Deng, Zepeng Lin, Zixiong Yu, Jiansheng Wei, Xiaojun
  Meng, and Min Zhang.
\newblock Dynamic sampling that adapts: Self-aware iterative data persistent
  optimization for mathematical reasoning.
\newblock In \emph{Findings of the Association for Computational Linguistics:
  ACL 2026}, 2026{\natexlab{a}}.
\newblock URL \url{https://aclanthology.org/2026.findings-acl.1412/}.

\bibitem[Rao et~al.(2026{\natexlab{b}})Rao, Yu, Liu, Chen, Li, Wang, Wei, Meng,
  and Zhang]{rao-etal-2026-mining}
Jun Rao, Zixiong Yu, Xuebo Liu, Guhan Chen, Jing Li, Hejin Wang, Jiansheng Wei,
  Xiaojun Meng, and Min Zhang.
\newblock Mining or synthesis? rethinking exploration efficiency in iterative
  alignment of mathematical reasoning.
\newblock In \emph{Findings of the Association for Computational Linguistics:
  EMNLP 2026}, 2026{\natexlab{b}}.
\newblock URL \url{https://aclanthology.org/2026.findings-emnlp.1097/}.

\bibitem[Schaul et~al.(2016)Schaul, Quan, Antonoglou, and
  Silver]{schaul2016prioritized}
Tom Schaul, John Quan, Ioannis Antonoglou, and David Silver.
\newblock Prioritized experience replay.
\newblock In \emph{International Conference on Learning Representations
  (ICLR)}, 2016.
\newblock URL \url{https://arxiv.org/abs/1511.05952}.

\bibitem[Schulman et~al.(2017)Schulman, Wolski, Dhariwal, Radford, and
  Klimov]{schulman2017ppo}
John Schulman, Filip Wolski, Prafulla Dhariwal, Alec Radford, and Oleg Klimov.
\newblock Proximal policy optimization algorithms, 2017.
\newblock URL \url{https://arxiv.org/abs/1707.06347}.

\bibitem[Shalev-Shwartz et~al.(2017)Shalev-Shwartz, Shamir, and
  Shammah]{shalevshwartz2017failures}
Shai Shalev-Shwartz, Ohad Shamir, and Shaked Shammah.
\newblock Failures of gradient-based deep learning.
\newblock In \emph{Proceedings of the 34th International Conference on Machine
  Learning (ICML)}, 2017.
\newblock URL \url{https://proceedings.mlr.press/v70/shalev-shwartz17a.html}.

\bibitem[Shallue et~al.(2019)Shallue, Lee, Antognini, Sohl-Dickstein, Frostig,
  and Dahl]{shallue2019parallelism}
Christopher~J. Shallue, Jaehoon Lee, Joseph Antognini, Jascha Sohl-Dickstein,
  Roy Frostig, and George~E. Dahl.
\newblock Measuring the effects of data parallelism on neural network training.
\newblock \emph{Journal of Machine Learning Research (JMLR)}, 2019.
\newblock URL \url{https://www.jmlr.org/papers/v20/18-789.html}.

\bibitem[Shao et~al.(2024)Shao, Wang, Zhu, Xu, Song, Bi, Zhang, Zhang, Li, Wu,
  and Guo]{shao2024deepseekmath}
Zhihong Shao, Peiyi Wang, Qihao Zhu, Runxin Xu, Junxiao Song, Xiao Bi, Haowei
  Zhang, Mingchuan Zhang, Y.~K. Li, Y.~Wu, and Daya Guo.
\newblock Deepseekmath: Pushing the limits of mathematical reasoning in open
  language models, 2024.
\newblock URL \url{https://arxiv.org/abs/2402.03300}.

\bibitem[Swayamdipta et~al.(2020)Swayamdipta, Schwartz, Lourie, Wang,
  Hajishirzi, Smith, and Choi]{swayamdipta2020cartography}
Swabha Swayamdipta, Roy Schwartz, Nicholas Lourie, Yizhong Wang, Hannaneh
  Hajishirzi, Noah~A. Smith, and Yejin Choi.
\newblock Dataset cartography: Mapping and diagnosing datasets with training
  dynamics.
\newblock In \emph{Proceedings of the 2020 Conference on Empirical Methods in
  Natural Language Processing (EMNLP)}, 2020.
\newblock URL \url{https://aclanthology.org/2020.emnlp-main.746/}.

\bibitem[Tian et~al.(2026{\natexlab{a}})Tian, Chen, Li, Ma, and
  Yu]{tian2026curvatureadaptiveconsistencyflowmatching}
Songtao Tian, Guhan Chen, Bohan Li, Jingyi Ma, and Zixiong Yu.
\newblock Curvature-adaptive consistency flow matching: Autonomous trajectory
  optimization via reinforcement learning.
\newblock In \emph{European Conference on Computer Vision (ECCV)},
  2026{\natexlab{a}}.
\newblock URL \url{https://arxiv.org/abs/2606.22394}.

\bibitem[Tian et~al.(2026{\natexlab{b}})Tian, Yu, Li, Chen, and
  Chen]{tian2026mddoanalyticalspectraloperator}
Songtao Tian, Zixiong Yu, Bohan Li, Guhan Chen, and Rui Chen.
\newblock Mddo: An analytical spectral operator for supervised contrastive
  representation learning on continuous signals, 2026{\natexlab{b}}.
\newblock URL \url{https://arxiv.org/abs/2611.38543}.

\bibitem[Toneva et~al.(2019)Toneva, Sordoni, Tachet~des Combes, Trischler,
  Bengio, and Gordon]{toneva2019forgetting}
Mariya Toneva, Alessandro Sordoni, Remi Tachet~des Combes, Adam Trischler,
  Yoshua Bengio, and Geoffrey~J. Gordon.
\newblock An empirical study of example forgetting during deep neural network
  learning.
\newblock In \emph{International Conference on Learning Representations
  (ICLR)}, 2019.
\newblock URL \url{https://openreview.net/forum?id=BJlxm30cKm}.

\bibitem[Vaswani et~al.(2017)Vaswani, Shazeer, Parmar, Uszkoreit, Jones, Gomez,
  Kaiser, and Polosukhin]{vaswani2023attentionneed}
Ashish Vaswani, Noam Shazeer, Niki Parmar, Jakob Uszkoreit, Llion Jones,
  Aidan~N. Gomez, Lukasz Kaiser, and Illia Polosukhin.
\newblock Attention is all you need.
\newblock In \emph{Advances in Neural Information Processing Systems
  (NeurIPS)}, 2017.
\newblock URL \url{https://arxiv.org/abs/1706.03762}.

\bibitem[Wang et~al.(2024)Wang, Ding, Rao, Liu, Shen, and Ding]{wang2024can}
Fei Wang, Liang Ding, Jun Rao, Ye~Liu, Li~Shen, and Changxing Ding.
\newblock Can linguistic knowledge improve multimodal alignment in
  vision-language pretraining?
\newblock \emph{ACM Transactions on Multimedia Computing, Communications and
  Applications (TOMM)}, 2024.
\newblock URL \url{https://doi.org/10.1145/3690640}.

\bibitem[Wang et~al.(2026{\natexlab{a}})Wang, Hao, Luo, Wei, Shu, Liu, Lin,
  Dong, and Chen]{wang2026scheduling}
Hong Wang, Zhezheng Hao, Jian Luo, Chenxing Wei, Yao Shu, Lei Liu, Qiang Lin,
  Hande Dong, and Jiawei Chen.
\newblock Scheduling your {LLM} reinforcement learning with reasoning trees.
\newblock In \emph{International Conference on Learning Representations
  (ICLR)}, 2026{\natexlab{a}}.
\newblock URL \url{https://openreview.net/forum?id=V4zln7XiJj}.

\bibitem[Wang et~al.(2026{\natexlab{b}})Wang, Liu, Wu, Jin, Chen, Xu, and
  Miao]{wang2026linear}
Tianle Wang, Jiayu Liu, Zhongyuan Wu, Shenghao Jin, Wei Chen, Hao Xu, and Ning
  Miao.
\newblock Linear dynamics in the {RLVR} training of large language models,
  2026{\natexlab{b}}.
\newblock URL \url{https://arxiv.org/abs/2601.04537}.

\bibitem[Wang et~al.(2025)Wang, Chen, Tian, He, and Chen]{Wang2025SERC}
Zhengshan Wang, Long Chen, Yifei Tian, Juan He, and C.~L.~Philip Chen.
\newblock Spatially enhanced refined classifier for cross-scene hyperspectral
  image classification.
\newblock \emph{IEEE Transactions on Geoscience and Remote Sensing (TGRS)},
  2025.
\newblock URL \url{https://doi.org/10.1109/TGRS.2024.3524631}.

\bibitem[Wang et~al.(2026{\natexlab{c}})Wang, Chen, Xie, Zhang, Cai, and
  Ding]{wang2026Teacher}
Zhengshan Wang, Long Chen, Xuelin Xie, Yang Zhang, Yunpeng Cai, and Weiping
  Ding.
\newblock Teacher–student instance-level adversarial augmentation for single
  domain generalized medical image segmentation.
\newblock \emph{IEEE Transactions on Medical Imaging (TMI)},
  2026{\natexlab{c}}.
\newblock URL \url{https://doi.org/10.1109/TMI.2025.3605162}.

\bibitem[Wang et~al.(2026{\natexlab{d}})Wang, Wang, Zhang, Wang, and
  Hou]{wang2026tracingloralearnscontinual}
Zhengshan Wang, Yingxu Wang, Yang Zhang, Xinxin Wang, and Yuchao Hou.
\newblock Tracing what lora learns in continual biomedical vision-language
  adaptation, 2026{\natexlab{d}}.
\newblock URL \url{https://arxiv.org/abs/2612.07248}.

\bibitem[Williams(1992)]{williams1992reinforce}
Ronald~J. Williams.
\newblock Simple statistical gradient-following algorithms for connectionist
  reinforcement learning.
\newblock \emph{Machine Learning}, 1992.
\newblock URL \url{https://doi.org/10.1007/BF00992696}.

\bibitem[Wu et~al.(2018)Wu, Rajeswaran, Duan, Kumar, Bayen, Kakade, Mordatch,
  and Abbeel]{wu2018variance}
Cathy Wu, Aravind Rajeswaran, Yan Duan, Vikash Kumar, Alexandre~M. Bayen, Sham
  Kakade, Igor Mordatch, and Pieter Abbeel.
\newblock Variance reduction for policy gradient with action-dependent
  factorized baselines.
\newblock In \emph{International Conference on Learning Representations
  (ICLR)}, 2018.
\newblock URL \url{https://openreview.net/forum?id=H1tSsb-AW}.

\bibitem[Wu et~al.(2025)Wu, Li, Chen, Wang, and
  Chen]{wu2026toolaugmentedpolicyoptimizationsynergizing}
Wenxun Wu, Yuanyang Li, Guhan Chen, Linyue Wang, and Hongyang Chen.
\newblock Tool-augmented policy optimization: Synergizing reasoning and
  adaptive tool use with reinforcement learning, 2025.
\newblock URL \url{https://arxiv.org/abs/2510.07038}.

\bibitem[Xu et~al.(2018)Xu, Honda, and Sugiyama]{xu2018linear}
Liyuan Xu, Junya Honda, and Masashi Sugiyama.
\newblock A fully adaptive algorithm for pure exploration in linear bandits.
\newblock In \emph{Proceedings of the Twenty-First International Conference on
  Artificial Intelligence and Statistics (AISTATS)}, 2018.
\newblock URL \url{https://proceedings.mlr.press/v84/xu18d.html}.

\bibitem[Yu et~al.(2026{\natexlab{a}})Yu, Jiang, Xu, and Wang]{HealthMamba}
Dahai Yu, Lin Jiang, Rongchao Xu, and Guang Wang.
\newblock Healthmamba: an uncertainty-aware spatiotemporal graph state space
  model for effective and reliable healthcare facility visit prediction.
\newblock In \emph{Proceedings of the Thirty-Fifth International Joint
  Conference on Artificial Intelligence (IJCAI)}, 2026{\natexlab{a}}.
\newblock URL \url{https://doi.org/10.24963/ijcai.2026/779}.

\bibitem[Yu et~al.(2026{\natexlab{b}})Yu, Xu, Jiang, and
  Wang]{yu2026energymamba}
Dahai Yu, Rongchao Xu, Lin Jiang, and Guang Wang.
\newblock Energymamba: An uncertainty-aware graph-enhanced selective state
  space model for energy consumption prediction.
\newblock In \emph{Proceedings of the 32nd ACM SIGKDD Conference on Knowledge
  Discovery and Data Mining (KDD)}, 2026{\natexlab{b}}.
\newblock URL \url{https://doi.org/10.1145/3770855.3818841}.

\bibitem[Yu et~al.(2025)Yu, Tian, and Chen]{yu2025divergence}
Zixiong Yu, Songtao Tian, and Guhan Chen.
\newblock Divergence of neural tangent kernel in classification problems.
\newblock In \emph{International Conference on Learning Representations
  (ICLR)}, 2025.
\newblock URL \url{https://openreview.net/forum?id=VEJzjAvaIy}.

\bibitem[Yu et~al.(2026{\natexlab{c}})Yu, Chen, Lai, Li, and
  Tian]{yu2026branch}
Zixiong Yu, Guhan Chen, Jianfa Lai, Bohan Li, and Songtao Tian.
\newblock Branch scaling manifests as implicit architectural regularization for
  improving generalization in overparameterized resnets.
\newblock In \emph{Proceedings of the 43rd International Conference on Machine
  Learning (ICML)}, 2026{\natexlab{c}}.
\newblock URL \url{https://openreview.net/forum?id=iWV5o07Bxv}.

\bibitem[Yu et~al.(2026{\natexlab{d}})Yu, Rao, Chen, Tian, Li, Wei, Zhang, and
  Meng]{yu-etal-2026-mathagent}
Zixiong Yu, Jun Rao, Guhan Chen, Songtao Tian, Bohan Li, Jiansheng Wei, Min
  Zhang, and Xiaojun Meng.
\newblock {M}ath{A}gent: Adversarial evolution of constraint graphs for
  mathematical reasoning data synthesis.
\newblock In \emph{Findings of the Association for Computational Linguistics:
  ACL 2026}, 2026{\natexlab{d}}.
\newblock URL \url{https://aclanthology.org/2026.findings-acl.1410/}.

\bibitem[Zhou et~al.(2026)Zhou, Ye, Xu, Zhu, Yang, Gong, and Shi]{zhou2026grpo}
Hongyi Zhou, Kai Ye, Erhan Xu, Jin Zhu, Ying Yang, Shijin Gong, and Chengchun
  Shi.
\newblock Demystifying group relative policy optimization: Its policy gradient
  is a {U}-statistic, 2026.
\newblock URL \url{https://arxiv.org/abs/2603.01162}.

\end{thebibliography}

\clearpage
\appendix
\twocolumn[
\begin{center}
    {\LARGE\bfseries
    The Matched-Outcome Paradox: Minimax Topologies\\
for Credit Assignment in Verifiable RL
    \par}

    \vspace{0.1in}

    {\Large
    Supplementary Material
    \par}

    \vspace{1em}
\end{center}
]

\section*{Supplementary Statement on AI Usage}
The core theoretical contributions of this work were developed independently by the authors. As all authors are non-native English speakers, we used large language models (LLMs) for language polishing. LLMs also assisted in writing the experimental code and in reorganizing and streamlining the presentation of the original proofs in the supplementary material. The authors reviewed and verified the final content and welcome corrections to any remaining errors or omissions.

\section{Experimental Protocols}
\label{app:empirical-protocol}

This appendix gives the protocols and the individual results of the experiments, together with a numerical evaluation of the population formulas.

\subsection{Finite-Sample Estimator and Uncertainty}

For a single task of order $h$, each episode independently samples the choices $I_S=(I_i)_{i\in S}$ from the current softmax policies and draws the reward from the conditional reward rule in Section~\ref{sec:model}:
\begin{equation}
 R\mid I_S\sim
 \begin{cases}
 \delta_1,& I_S=j_S,\\
 \operatorname{Bernoulli}(q^{-1}),& I_S\ne j_S,
 \end{cases}
 \label{eq:empirical-kernel}
\end{equation}
where $j_S=(j_i)_{i\in S}$ is the tuple of correct choices. Equation~\eqref{eq:empirical-kernel} is exactly the conditional reward rule in Section~\ref{sec:model}. It has the same distribution as resampling the finite-field features and retaining only the selected coordinates and the reward, without revealing the features or target. With the fixed baseline $q^{-1}$, one minibatch of size $B$ gives
\begin{equation}
\begin{aligned}
 \widehat g
 &=\frac1B\textstyle\sum\limits_{b=1}^B
   (R^{(b)}-q^{-1})\nabla_\theta\log p(I^{(b)}),\\
 \widehat{\operatorname{SNR}}
 &={\norm{\E[\widehat g]}}/
 {\sqrt{\widehat{\mathrm{tr}\,\mathrm{Cov}}(\widehat g)}}.
\end{aligned}
 \label{eq:empirical-snr}
\end{equation}
The numerator in Eq.~\eqref{eq:empirical-snr} is the exact population-gradient norm at the current policy, and the denominator is the trace standard error estimated from the same diagnostic minibatch. At uniform initialization, the score $s_i=\nabla_{\theta_i}\log p_i(I_i)$ of one selector satisfies
\begin{align*}
 \E[(R-q^{-1})s_i]
 &=\cq d^{-h}(e_{j_i}-d^{-1}\one),\\
 \norm{\E[(R-q^{-1})s_i]}^2
 &=\cq^2d^{-2h}(1-d^{-1}),
\end{align*}
and the measured SNR therefore reflects the vanishing gradient term and not the balance of the rewards.

The matched-statistics experiment fixes $q=3$, $h\in\{2,3,4\}$, $d\in\{8,12,16\}$, 20 repetitions, 32,768 diagnostic episodes per repetition, and group size eight. Success and mixed-group intervals are Wilson intervals. Reward-variance intervals transform the success interval through $p(1-p)$, which is monotone over the observed range. SNR intervals are seeded nonparametric bootstrap intervals over the 20 independent diagnostic streams.

The training experiments of Figures~\ref{fig:selector-direct}, \ref{fig:selector-schedules}, and~\ref{fig:selector-extensions} use minibatches of $B=4{,}096$ episodes, learning rate $\eta=2$, target competence $0.5$, and 40 runs per cell. In each episode, a task is drawn according to the control weights. The reward is sampled from a Bernoulli distribution with the success probability specified by the task's verifier. For equality tasks, this gives Eq.~\eqref{eq:empirical-kernel}. Time is $\eta$ times the number of steps, and the threshold is checked after every step. The budget is at least four times the flow prediction for direct training of the largest task of the family, and 24 times the direct-training time of a single pair for the graphs. Runs that miss the threshold are right-censored. Medians are Kaplan--Meier medians, and intervals are $95\%$ bootstrap intervals over runs. At least 33 of the 40 runs reach the threshold in every cell.

The five controls of Figure~\ref{fig:selector-schedules}a are direct training of $\{1,2,3\}$; peeling, which trains $\{1,2\}$ and switches to $\{2,3\}$ once primitives 1 and 2 reach the threshold; peeling with fixed durations, which trains each stage for the duration $\tau_\ell$ of Theorem~\ref{thm:intrinsic-core} without observing the competences and then replays both tasks uniformly; uniform mixing of the three tasks; and a greedy control, which puts unit mass on the task $S$ that maximizes $\sum_{i\in S}(a-\pi_i)_+\pi_i^2(1-\pi_i)^2\prod_{i'\in S\setminus\{i\}}\pi_{i'}$. The graphs of Figure~\ref{fig:selector-schedules}b are a path on six primitives, two disjoint paths on three primitives, and three disjoint edges. They are trained one tree edge after another, switching once the new endpoints of the current edge reach the threshold, and, for comparison, by uniform mixing of their edges. Flow predictions integrate Eq.~\eqref{eq:controlled-competence-flow} numerically for the same controls.

\subsection{Numerical Evaluation of the Population Formulas}
\label{sec:finite-range-audit}

\begin{figure*}[t]
    \centering
    \includegraphics[width=0.99\textwidth]{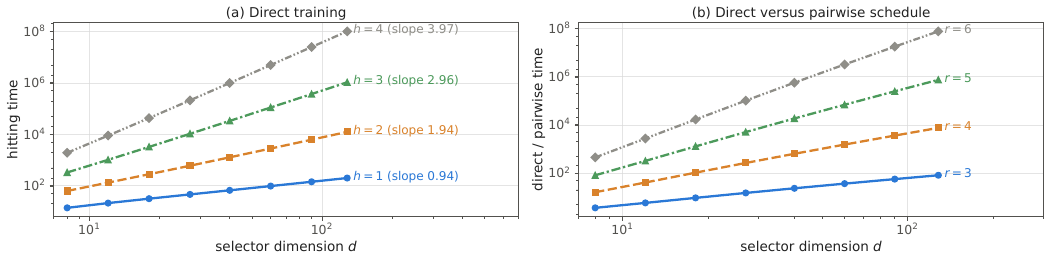}
\caption{Numerical evaluation of the population formulas. Panel (a) evaluates Eq.~\eqref{eq:direct-time} by adaptive ODE integration and independent quadrature. Panel (b) shows the direct-to-pairwise ratio computed from the same integrals. The curves contain no sampled rewards.}
    \label{fig:numerical-illustration}
\end{figure*}

Two independent evaluations of \eqref{eq:direct-time} recover the predicted exponent. For $q=3$, target $a=0.5$, $h\in\{1,2,3,4\}$, and $d\in\{8,12,18,27,40,60,90,128\}$, the fitted log--log slopes on the largest five dimensions are $0.942$, $1.944$, $2.960$, and $3.967$, against the predicted $1,2,3,4$ (Figure~\ref{fig:numerical-illustration}a). Adaptive Dormand--Prince hitting times and independent quadrature differ by at most $5.758\times10^{-7}$ in relative terms. Evaluating the same integrals for the pairwise construction at $d=128$ gives direct-to-pairwise ratios $82.0$, $7.61\times10^3$, $7.55\times10^5$, and $7.82\times10^7$ for $r=3,4,5,6$ (Figure~\ref{fig:numerical-illustration}b).

\subsection{Additional Numerical Details}

\begin{figure}[t]
\centering
\includegraphics[width=0.99\columnwidth]{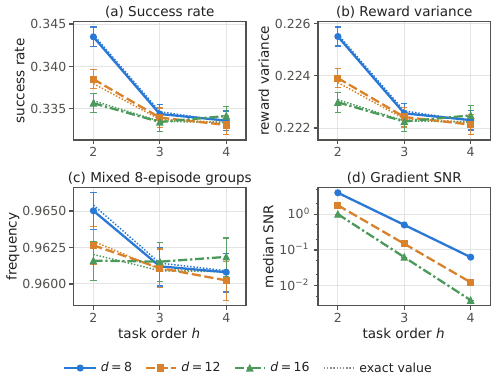}
\caption{Outcome statistics and gradient SNR at initialization, from 20 streams of 32,768 episodes per cell. (a)--(c) Success rate, reward variance, and frequency of mixed 8-episode groups, with exact values dotted. (d) Median gradient SNR. Bars are $95\%$ intervals.}
\label{fig:matched-statistics}
\end{figure}

In the matched-statistics experiment (Figure~\ref{fig:matched-statistics}), the success rate lies in $[0.3331,0.3435]$, the reward variance in $[0.2221,0.2255]$, and the mixed-group frequency in $[0.9602,0.9650]$ across the nine cells. The largest absolute deviations of the three statistics from their theoretical values are $7.8\times10^{-4}$, $2.6\times10^{-4}$, and $1.1\times10^{-3}$. The median initial SNR falls from $3.97$ at $(h,d)=(2,8)$ to $0.00390$ at $(4,16)$, and at fixed $d$, raising the order from two to four lowers it by factors of $63.6$, $143$, and $256$ for $d=8,12,16$.

In the training experiments, the ratio of the median time to the flow prediction lies in $[0.974,1.082]$ for direct training in every cell except $(h,d)=(2,4)$, where it is $1.146$. There, one step of length $\eta=2$ is $13\%$ of the prediction $T_2(0.5)$. For the family of Example~\ref{ex:running}, the ratio lies in $[0.998,1.052]$ for peeling and in $[0.993,1.023]$ for uniform mixing, and for direct training in $[1.003,1.036]$ up to $d=32$ and $1.314$ at $d=48$, where 37 of the 40 runs reach the threshold. The greedy control is never faster than peeling in median, and the fastest single run of any control takes $1.044$ times the lower bound of Theorem~\ref{thm:intrinsic-core}. Peeling with fixed durations reaches the threshold within its planned stages in every run, at $5.7$ to $7.4$ times the time of adaptive peeling. For the graphs, the ratio lies in $[0.998,1.054]$ for the spanning-forest schedule and in $[1.010,1.046]$ for uniform mixing. At $d=32$, the times relative to the path are $1.57$ and $2.11$ for two and three components, against the predicted $1.55$ and $2.09$.

The three verifiers of Figure~\ref{fig:selector-extensions}a succeed with probability $1/q+\cq f(z)$ for $f=z_1z_2$, $f=(z_1+z_2)/2$, and $f=(z_1+z_2+2z_1z_2)/4$. For $d$ from 8 to 48, the ratio of the median time to the flow prediction lies in $[0.987,1.064]$, $[1.033,1.065]$, and $[1.018,1.060]$, respectively. For the partial-credit verifier, the normalized derivative of Theorem~\ref{thm:leap-flow} rises from $\cq/4$ to $\cq/2$ during the stage, and the theorem therefore bounds its time between $2T_1(0.5)$ and $4T_1(0.5)$. The medians lie between $2.84$ and $3.54$ times $T_1(0.5)$. Figure~\ref{fig:selector-extensions}b uses groups of $K=8$ episodes of one task and the group-mean baseline, whose expected update is $1-1/K$ times the population gradient. At initialization, the fraction of mixed groups is $0.966$, $0.961$, and $0.961$ for $h=2,3,4$. The ratio of the median time to $\tfrac87T_h(0.5)$ lies in $[0.957,1.100]$ in every cell except $(h,d)=(2,4)$, where it is $1.114$.

\subsection{Transformer Experiment}
\label{app:transformer}

The policy of Figure~\ref{fig:smallnet} is one Transformer encoder layer with width 16, two attention heads, a feed-forward width of 32, GELU activations, and no dropout or positional encoding. Each primitive of a task is a token with a learned embedding, and a shared output layer maps every token to logits over the $d$ choices. The output layer starts at zero, so the policy starts uniform, and the choices of all primitives are sampled in parallel. Each seed draws distinct correct choices for the primitives and uses the same initialization and correct choices for every order and control. Rewards follow Assumption~\ref{ass:equality} with $q=3$. Every step samples 2,048 episodes of one task in groups of eight, subtracts the group-mean reward, and applies Adam with learning rate $0.002$. A run reaches the threshold when, with the target task as input, every primitive puts probability at least $0.5$ on its correct choice, which is checked after every step. Peeling trains $\{1,2\}$ until both primitives reach the threshold and then trains $\{2,3\}$. Uniform mixing draws one of the three tasks at every step. The steps of all stages count toward the time.

Each cell has 20 seeds and a budget of 2,400 steps, extended up to 96,000 steps for seeds that had not reached the threshold. Medians are Kaplan--Meier medians with right censoring at the budget. In 30 of the 32 cells, at least 16 seeds reach the threshold. Direct training of order three at $d=32$ reaches it in 10 seeds within 96,000 steps, and direct training of order four at $d=12$ in 5 seeds within 48,000 steps, which gives the lower bound in Figure~\ref{fig:smallnet}a. Before training, 20 streams of 32,768 episodes per cell measure the three outcome statistics, which lie within $1.5\times10^{-3}$ of their exact values $p=1/3+\tfrac23d^{-h}$, $p(1-p)$, and $1-p^8-(1-p)^8$. The ratio of the median number of episodes of direct training to that of peeling is $0.74$, $1.00$, $1.39$, $2.26$, $4.73$, $16.7$, and $85.4$ for $d=4,6,8,12,16,24,32$.

\section{Details for General Verifiers}
\label{app:protocols}

This appendix discusses cancellation for general verifiers and characterizes when Assumption~\ref{ass:no-cancel} holds.

\subsection{Effective Order and Cancellation}
\label{app:effective-order-details}

The effective order depends on the primitive. If the reduced polynomial \eqref{eq:effective-coefficient} is $\beta_{\{1\}}\pi_1+\beta_{\{1,2\}}\pi_1\pi_2$ with positive coefficients and no term in $\pi_2$ alone, then $o_1^{\rm eff}=1$ and $o_2^{\rm eff}=2$. Such a stage is not permutation invariant and lies outside Theorem~\ref{thm:leap-flow}. Its flow first brings primitive 1 to a constant competence in time of order $d$, after which the product supplies a term of order one for primitive 2, which then also needs time of order $d$. The stage therefore takes time of order $d$ rather than $d^2$, as if it were two stages of a schedule. The coefficient of the term of order one for primitive 2 must still include, with sign, every set $A$ whose unknown part is $\{2\}$. The coefficients therefore have to be recomputed from Definition~\ref{def:effective-order} and cannot be obtained by deleting the learned variables from a list of supports.

The size of a task counts every primitive that the task involves, whereas substituting the learned primitives removes them from the exponent, and all surviving terms are then summed in the derivative. A large task can therefore have effective order one, and a positive low-order coefficient can still be canceled by other terms. Moreover, a derivative that is nonzero at one point need not keep its sign over a whole stage, and a lower bound $\gamma_j$ that decreases with $d$ can add a polynomial cost even when the effective order is one. Assumption~\ref{ass:no-cancel} excludes these cases by bounding the entire derivative from below and above over the whole range of learned competences.

\begin{remark}[A positive coefficient is not sufficient]
\label{rem:raw-amplitude}
For the verifier $V(z_1,z_2)=z_1(1-z_2)$ after Definition~\ref{def:effective-order}, the coefficient of $z_1$ is positive, but after substituting a learned competence $\pi_2$ the coefficient of $\pi_1$ is
$\beta_{\{1\}}(\pi_2)=1-\pi_2$. It vanishes at $\pi_2=1$, and Eq.~\eqref{eq:effective-derivative-condition} fails. Restricting to $\pi_2\le1-\varepsilon$ leaves a coefficient of at least $\varepsilon$, and the upper bound on the hitting time carries a factor $\varepsilon^{-1}$. An equality task instead has normalized stage derivative 
\[\textstyle\cq\prod_{k\in O_j}\bar\pi_k\in[\cq a_0^{|O_j|},\cq].\] 
Increasing a learned competence cannot cancel the next stage, and a bounded task size keeps the lower bound independent of $d$ and $r$.
\end{remark}

\subsection{When Assumption~\ref{ass:no-cancel} Holds}
\label{app:signed-flow-certificates}

For a verifier, Assumption~\ref{ass:no-cancel} is a statement about the effective order. The stage objective is the reduced polynomial \eqref{eq:effective-coefficient} with $N=N_j$ and $\bar\pi$ the learned competences. For any $i\in N$ and a common value $x$ of the new competences,
\begin{equation}
 \frac{\partial J_{V,\bar\pi}}{\partial \pi_i}
      (x\one_N)
    =\textstyle\sum\limits_{B\subseteq N:\,i\in B}
      \beta_B(\bar\pi)x^{|B|-1}.
    \label{eq:effective-diagonal-derivative}
\end{equation}
Coefficients of sets of the same size add before a gradient is obtained, and terms of different sizes coexist along the trajectory. If the objective is permutation invariant over $N$, then $\beta_B$ depends on $B$ only through $|B|$. Write $\beta_s$ for its value at $|B|=s$ and $\ell=|N|$, so that Eq.~\eqref{eq:effective-diagonal-derivative} equals $\sum_{s=1}^{\ell}\binom{\ell-1}{s-1}\beta_sx^{s-1}$, and for $1\le e\le\ell$ let
\[
  \textstyle  P_e(x)=\sum\limits_{s=e}^{\ell}\binom{\ell-1}{s-1}\beta_s(\bar\pi)x^{s-e}.
\]

\begin{lemma}[When Assumption~\ref{ass:no-cancel} holds]
\label{lem:no-cancel}
Let the stage objective $F_j$ be invariant under permutations of $N_j$.
\begin{enumerate}[label=(\roman*),leftmargin=*,nosep]
\item Inequality~\eqref{eq:effective-derivative-condition} holds with $\leff_j=e$ if and only if, for all $\bar\pi\in[a_0,1]^{O_j}$, $\beta_s(\bar\pi)=0$ for $1\le s<e$ and $\gamma_j\le P_e(x)\le K_j\gamma_j$ for $0<x\le a_1$.
\item Suppose that $v_A\ge0$ for every nonempty $A$, that $v_A>0$ for some $A$ that meets $N_j$, and that the learned competences start the stage in $[a_0,1]$. Then Assumption~\ref{ass:no-cancel} holds, with $\leff_j$ the smallest $|A\cap N_j|$ over the sets $A$ that meet $N_j$ and have $v_A>0$.
\end{enumerate}
\end{lemma}

\begin{proof}
(i) For $1\le e\le\ell$,
\[
 \textstyle   x^{1-e}\frac{\partial J_{V,\bar\pi}}{\partial \pi_i}(x\one_N)
    =\sum_{s<e}\binom{\ell-1}{s-1}\frac{\beta_s}{x^{e-s}}
    +P_e(x).
\]
As $x\to0$, the first sum is dominated by its term with the smallest $s$ and a nonzero coefficient, so it is bounded on $0<x\le a_1$ only if all its coefficients vanish, and the normalized derivative is then $P_e(x)$. Both statements must hold for every admissible $\bar\pi$.

(ii) Nonnegative coefficients give $\partial F_j/\partial\pi_k\ge0$ for every selector $k$, so no competence decreases, and the learned competences stay in $[a_0,1]$. On $[a_0,1]^{O_j}$, every product in $\beta_B(\bar\pi)$ is at least $a_0^{|O_j|}$, so $\beta_s(\bar\pi)>0$ exactly when $v_A>0$ for some $A$ with $|A\cap N_j|=s$, whatever the value of $\bar\pi$. With $e$ the smallest such $s$, this gives $\beta_s=0$ for $1\le s<e$, and, since all terms of $P_e$ are nonnegative and $x\le1$,
\[
 \textstyle   \binom{\ell-1}{e-1}a_0^{|O_j|}v_{\min}
    \le P_e(x)
    \le\sum\limits_{s=e}^{\ell}\binom{\ell-1}{s-1}\sum_{A\ne\emptyset}v_A,
\]
where $v_{\min}$ is the smallest positive $v_A$ with $|A\cap N_j|=e$. Neither bound depends on $d$, and part~(i) gives Assumption~\ref{ass:no-cancel} with $\gamma_j$ the lower bound and $K_j\gamma_j$ the upper bound.
\end{proof}

Part~(i) says that every new selector has effective order $e$ for all admissible values of the learned competences, that the coefficient of order $e$ is positive, since $P_e(0)=\binom{\ell-1}{e-1}\beta_e$, and that the terms of higher order do not cancel it during the stage. When $e=\ell$, $P_\ell=\beta_\ell(\bar\pi)$ does not depend on $x$, and the condition reduces to $\gamma_j\le\beta_{N_j}(\bar\pi)\le K_j\gamma_j$. Part~(ii) covers equality tasks and the additive and partial-credit verifiers of Section~\ref{sec:experiments}.

A learned selector that takes part in a stage only needs a competence $\bar\pi_k(t)\in[a_0,1]$. It is substituted into $F_j$ and may keep following the full gradient while it remains in that region. For equality tasks it contributes the factor $\prod_{k\in O_j}\bar\pi_k$ to the leading coefficient and no further power of $\pi$. Learned selectors outside the current task do not enter the stage objective, and stages with $\ell_j=0$ add no cost.

\section{Proofs}
\label{app:proofs}

\subsection{Symmetry of the Selector Flow}
\label{app:selector-symmetry}

For selector $i$, choose a bijection $\kappa_i:[d]\to[d]$ with $\kappa_i(j_i)=1$ and write the logits in canonical coordinates as
\[
    \vartheta_{i,k}=\theta_{i,\kappa_i^{-1}(k)}.
\]
Coordinate $1$ is the correct choice and coordinates $2,\ldots,d$ are the wrong ones. The group $\mathfrak S_{d-1}$ acts on $\vartheta_i$ by permuting only the wrong coordinates. For a set $N$ of new selectors, the product action $(\mathfrak S_{d-1})^N$ acts independently within the selectors. If $F(\bar\pi,\pi_N)$ is permutation invariant in the competences of the new selectors, $\mathfrak S_N$ also acts by permuting the selectors in canonical coordinates. These are the two symmetries used in the flow proofs, namely the symmetry among the wrong coordinates of one selector and the exchangeability of the new selectors.

\begin{lemma}[Invariant manifold]
\label{lem:selector-symmetry}
Let
\[
    \Phi_t(\vartheta_N)
    =F\!\left(\bar\pi(t),
      \bigl((\softmax\vartheta_i)_1\bigr)_{i\in N}\right),
\]
where $F$ is smooth, invariant under permutations of $N$, and $\bar\pi(t)$ is any fixed or externally controlled trajectory of the learned competences. Euclidean gradient flow $\dot\vartheta_N=\nabla\Phi_t(\vartheta_N)$ from zero initialization remains in the fixed-point set of $\mathfrak S_N\ltimes(\mathfrak S_{d-1})^N$. Consequently, there are scalar functions $\lambda(t),\mu(t)$ such that every new selector has logit $\lambda(t)$ on its correct choice and logit $\mu(t)$ on each wrong choice. Its competence is the common value
\begin{equation}
    \pi(t)=\frac{e^{\lambda(t)}}{e^{\lambda(t)}+(d-1)e^{\mu(t)}}.
    \label{eq:canonical-selector-probability}
\end{equation}
\end{lemma}

\begin{proof}
Every element $g$ of the displayed group is an orthogonal permutation matrix on the concatenated logits. Softmax is equivariant under coordinate permutations, and the assumed symmetry of $F$ gives $\Phi_t(g\vartheta)=\Phi_t(\vartheta)$. Differentiating this identity yields $\nabla\Phi_t(g\vartheta)=g\nabla\Phi_t(\vartheta)$. Hence, if $\vartheta(t)$ solves the flow, then $g\vartheta(t)$ solves the same nonautonomous flow from the same initial point. The vector field is smooth, so uniqueness gives $g\vartheta(t)=\vartheta(t)$ for every $g$ and $t$. The fixed points are exactly the logits having the stated two-level form, and Eq.~\eqref{eq:canonical-selector-probability} follows from softmax.
\end{proof}

\subsection{Proof of Lemma~\ref{lem:selector-reward} and Finite-Field Realization}
\begin{proof}
By the conditional reward rule in Section~\ref{sec:model} and total expectation,
\begin{align*}
 \E[R_S]
  &  \textstyle  =\E\!\left[\frac1q+\cq\prod_{i\in S}Z_i\right]\\
  &  \textstyle  =\frac1q+\cq\prod_{i\in S}\E[Z_i]   =\frac1q+\cq\prod_{i\in S}\pi_i,
\end{align*}
where the second equality follows from the independence of the selectors. This proves Eq.~\eqref{eq:selector-objective}.

\paragraph{Finite-Field Realization.} Consider the verifier of Example~\ref{ex:finite-field} and condition on the selected coordinates $(I_i)_{i\in S}$. The terminal prediction error is
\begin{equation}
   \textstyle \widehat Y_\alpha-Y_\alpha
    =\sum_{i\in S}\alpha_i
      \bigl(X_{i,I_i}-X_{i,j_i}\bigr).
    \label{eq:selector-terminal-error}
\end{equation}
If $I_i=j_i$ for every primitive in $S$, the prediction error vanishes and success is deterministic. Otherwise, choose $k\in S$ with $I_k\ne j_k$. Conditional on all feature coordinates except $X_{k,I_k}$, this coordinate remains uniform and independent because the features are independent of the selector choices and $I_k\ne j_k$. Since $\alpha_k\ne0$, multiplication by $\alpha_k$ is a bijection of $\F_q$, and adding the fixed remainder preserves uniformity. Thus the prediction error is uniform on $\F_q$ and equals zero with probability exactly $1/q$. This proves that the finite-field verifier realizes the conditional reward rule in Section~\ref{sec:model}, and hence the kernel in Eq.~\eqref{eq:empirical-kernel}.
\end{proof}

\subsection{Proof of Theorem~\ref{thm:direct-flow}}
\begin{proof}
Write the selectors of the task in the canonical coordinates of Appendix~\ref{app:selector-symmetry}. The objective is invariant under permutations of these selectors and under permutations of their wrong coordinates. Lemma~\ref{lem:selector-symmetry} therefore gives one logit $\lambda(t)$ on the correct choice and one value $\mu(t)$ on the wrong choices in every selector of the task. Thus
\[
\pi=\frac{e^\lambda}{e^\lambda+(d-1)e^\mu}.
\]
Lemma~\ref{lem:selector-reward} gives $J=q^{-1}+\cq\pi^h$ on this invariant manifold. Before restricting to the manifold, the derivative with respect to the competence of any one selector is
\[
  \textstyle  \frac{\partial J}{\partial\pi_i}
    =\cq\prod_{k\ne i}\pi_k
    =\cq\pi^{h-1}.
\]
For softmax, the derivative with respect to the logit of the correct choice is $\partial\pi_i/\partial\lambda=\pi(1-\pi)$. Every wrong choice has probability $(1-\pi)/(d-1)$, and
\[
  \textstyle  \frac{\partial\pi_i}{\partial\mu}
    =-\pi\frac{1-\pi}{d-1}
\]
for each individual wrong logit. Euclidean gradient ascent therefore obeys
\begin{align*}
    \dot\lambda&\textstyle=\frac{\partial J}{\partial\pi_i}\pi(1-\pi)
      =\cq\pi^h(1-\pi),\\
    \dot\mu&\textstyle=-\frac{1}{d-1}\frac{\partial J}{\partial\pi_i}\pi(1-\pi)
      =-\frac{\cq}{d-1}\pi^h(1-\pi).
\end{align*}

Let $\xi=\lambda-\mu$. The two-level softmax is $\pi=(1+(d-1)e^{-\xi})^{-1}$, hence $d\pi/d\xi=\pi(1-\pi)$. It follows that
\begin{align*}
    \dot\pi
    &=\pi(1-\pi)(\dot\lambda-\dot\mu)
 \textstyle   =\cq\frac{d}{d-1}\pi^{h+1}(1-\pi)^2,
\end{align*}
which is Eq.~\eqref{eq:pi-flow}. The right-hand side is positive on $(0,1)$, so the first hitting time of any $a\in(1/d,1)$ is obtained by separation of variables:
\[
    T_h(a)=\frac{d-1}{\cq d}
      \int_{1/d}^{a}u^{-h-1}(1-u)^{-2}\,du.
\]
For fixed $a<1$,
\[
    1\le(1-u)^{-2}\le(1-a)^{-2}
    \qquad (1/d\le u\le a),
\]
while
\[
    \int_{1/d}^{a}u^{-h-1}\,du
    =\frac{d^h-a^{-h}}{h}.
\]
The prefactor $(d-1)/(\cq d)$ is bounded above and below by positive $q$-dependent constants for $d\ge2$. These comparisons prove the claimed $\Theta_{q,a,h}(d^h)$ rate.
\end{proof}

\subsection{Proof of Corollary~\ref{cor:mixed-groups}}
\begin{proof}
For $K$ independent Bernoulli rewards with success probability $J_S$, the complement of a mixed group is the disjoint union of the all-success and all-failure events. Its probability is therefore $J_S^K+(1-J_S)^K$. At uniform initialization, Lemma~\ref{lem:selector-reward} gives $J_S=q^{-1}+\cq d^{-h}\to q^{-1}$ for every fixed $h$, and the variance of a binary reward is $J_S(1-J_S)\to q^{-1}(1-q^{-1})=(q-1)/q^2$. Continuity yields the displayed limits. The mixed-group limit is positive because $p^K+(1-p)^K<p+(1-p)=1$ for $p=q^{-1}\in(0,1)$ and $K\ge2$. None of the limits depends on $h$, whereas by Theorem~\ref{thm:direct-flow} the hitting time is of order $d^h$.
\end{proof}

\subsection{Proof of Proposition~\ref{prop:duality}}
\begin{proof}
Let the right-hand side of Eq.~\eqref{eq:peeling-core-duality} be $k_{\rm c}$. For any covering sequence and nonempty $U\subseteq P_{\mathcal H}$, let $S_j$ be its first support intersecting $U$. Then $D_{j-1}\cap U=\varnothing$, and hence
\[
    |S_j\cap U|\le |S_j\setminus D_{j-1}|=\ell_j.
\]
Taking the minimum over supports touching $U$, then the maximum over $U$, shows $k_{\rm c}\le\max_j\ell_j$. Minimizing over covering sequences gives $k_{\rm c}\le\mathsf L(\mathcal H)$.

For the reverse inequality, start with $D=\varnothing$. If $U=P_{\mathcal H}\setminus D$ is nonempty, the definition of $k_{\rm c}$ implies that some $S\in\mathcal H$ satisfies
\[
    1\le |S\cap U|
    =|S\setminus D|\le k_{\rm c}.
\]
The task chosen by peeling minimizes $|S\setminus D|$ among the tasks with $|S\setminus D|\ge1$, so it satisfies the same bound. Append it and replace $D$ by $D\cup S$. At least one primitive is added, so the procedure terminates in at most $|P_{\mathcal H}|$ iterations and covers $P_{\mathcal H}$ with at most $k_{\rm c}$ new primitives per step. A support already used cannot be selected again because it has empty intersection with the residual set. Thus $\mathsf L(\mathcal H)\le k_{\rm c}$, which proves the duality and shows that peeling attains the minimum.
\end{proof}

\subsection{Proof of Theorem~\ref{thm:intrinsic-core}}
\begin{proof}
We first derive the controlled population flow. Put $A_d=\cq d/(d-1)$. Along any trajectory, the realized weights $w_S(t)$ form a bounded measurable function of time, and the resulting logit vector field is Lipschitz in the logits uniformly in $t$. Carath\'eodory solutions of this open-loop system are therefore unique, and the argument of Lemma~\ref{lem:selector-symmetry}, applied to the wrong coordinates of every selector, shows that wrong-coordinate symmetry within each selector is preserved from zero logits. Differentiating Eq.~\eqref{eq:unit-task-control} and repeating the two-level softmax calculation from Theorem~\ref{thm:direct-flow} gives, for almost every $t$,
\begin{equation}
    \dot\pi_i
    =A_d\pi_i^2(1-\pi_i)^2
      \sum_{S\ni i}w_S(t)
      \prod_{i'\in S\setminus\{i\}}\pi_{i'}.
    \label{eq:controlled-competence-flow}
\end{equation}
This identity allows arbitrary measurable feedback in the weights. It uses only their realized values along the absolutely continuous trajectory.

Choose a core $U$ attaining Eq.~\eqref{eq:peeling-core-duality} and set $M(t)=\max_{i\in U}\pi_i(t)$. Every support touching $U$ contains at least $k$ primitives of $U$. For any maximizing $i\in U$, each product in Eq.~\eqref{eq:controlled-competence-flow} contains at least $k-1$ other core competences and is at most $M^{k-1}$ after every outside-core factor is bounded by one. Also $\pi_i^2(1-\pi_i)^2\le M^2$ and $\sum_{S\ni i}w_S(t)\le1$. The upper Dini derivative of a finite maximum is bounded by the largest derivative among its maximizers, so
\[
    D^+M(t)\le A_dM(t)^{k+1}.
\]
Scalar comparison, or equivalently integration of $M^{-k}$, shows that $M$ cannot move from $1/d$ to $a$ before
\[
    \frac1{A_d}\int_{1/d}^{a}u^{-k-1}\,du
    =\frac{d-1}{\cq d}\frac{d^k-a^{-k}}k.
\]
For every primitive to reach $a$, the maximum $M$ must in particular reach $a$, which proves the lower bound. Notice that the argument already replaced every outside-core competence by its most favorable value one. Since $(1-u)^{-2}\le(1-a)^{-2}$ on $[1/d,a]$, the lower bound is at least $(1-a)^2T_k(a)$.

For the upper bound, use the peeling sequence and fixed durations in the theorem. At the start of stage $j$, the selectors in $N_j=S_j\setminus D_{j-1}$ have not appeared in an earlier task and remain exactly uniform. The learned selectors in $O_j=S_j\cap D_{j-1}$ have competence at least $a$. During this stage put unit mass on $S_j$. The new selectors remain symmetric with common competence $\rho$, while every learned competence is nondecreasing by Eq.~\eqref{eq:controlled-competence-flow}. Hence
\begin{align*}
\dot\rho
    &=A_d\left(\textstyle\prod_{i\in O_j}\pi_i\right)
      \rho^{\ell_j+1}(1-\rho)^2\\
    &\ge A_da^{h_{\max}}\rho^{\ell_j+1}(1-\rho)^2.
\end{align*}
Since \[\tau_\ell=a^{-h_{\max}}T_\ell(a)=(A_da^{h_{\max}})^{-1}\int_{1/d}^{a}u^{-\ell-1}(1-u)^{-2}du,\] comparison with the scalar equation on the right shows that after the
precomputed time $\tau_{\ell_j}$ every new selector has competence at least $a$. The stage runs for its full planned duration even if that threshold was crossed earlier, and the schedule uses no observation of the competences. Induction completes all $m$ stages and proves the upper bound with every selector following its full gradient. Finally, a primitive outside $P_{\mathcal H}$ occurs in no product in Eq.~\eqref{eq:unit-task-control}, so all of its logits have zero derivative. The asymptotic statement follows from $\int_{1/d}^{a}u^{-\ell-1}(1-u)^{-2}du=\Theta_{a,\ell}(d^\ell)$.
\end{proof}

\subsection{Proof of Corollary~\ref{cor:pairwise-staircase}}
\begin{proof}
Write $c=c(G)$ and retain $A_d$ from Eq.~\eqref{eq:controlled-competence-flow}. For the upper bound, choose a spanning tree in each component and a root edge in each tree. Process the root edge first and then process every remaining tree edge after its parent endpoint has been reached. The first edge of each component has $\ell=2$ and every other tree edge has $\ell=1$. The schedule of Theorem~\ref{thm:intrinsic-core} therefore costs $O_{q,a}(cd^2+(r-2c)d)$.

For the lower bound on the total work, define
\[
    \Psi_d(x)=\int_{1/d}^{x}\frac{du}{u^2(1-u)^2}.
\]
The pairwise specialization of Eq.~\eqref{eq:controlled-competence-flow} gives
\begin{align*}
    \frac d{dt}\textstyle\sum_i\Psi_d(\pi_i)
    &\textstyle=A_d\sum\limits_{\{i,j\}\in E}w_{ij}(t)(\pi_i+\pi_j)\le 2A_d.
\end{align*}
At the target time the potential is at least $r\Psi_d(a)$. Moreover, $\Psi_d(a)=\Theta_a(d)$: the upper bound follows by replacing $(1-u)^{-2}$ with $(1-a)^{-2}$, while for $d\ge2/a$ the interval $[1/d,2/d]$ alone contributes $d/2$; the remaining finitely many admissible $d$ are absorbed in the $a$-dependent constants. Thus every control satisfies $T(w)=\Omega_{q,a}(rd)$.

It remains to charge the cost of a first pair to each component separately. For a component $C$, let
\[
    M_C(t)=\max_{i\in C}\pi_i(t),\qquad
    W_C(t)=\sum_{e\subseteq C}w_e(t).
\]
As a finite maximum of absolutely continuous functions, $M_C$ is absolutely continuous. For almost every $t$, $\dot M_C(t)=\dot\pi_i(t)$ for any maximizing vertex $i$. Since every neighbor of $i$ has competence at most $M_C(t)$,
\[
  \dot M_C(t) \le A_d W_C(t) M_C(t)^3
  \quad\text{for a.e. } t.
\]
Let $t_C$ be the first time $M_C$ reaches $a$. Integrating the differential inequality for $M_C^{-2}$ yields
\[
    \int_0^{t_C}W_C(t)\,dt
    \ge\frac{d^2-a^{-2}}{2A_d}.
\]
Any time at which every selector reaches $a$ is at least every $t_C$. Summing over components and using $\sum_CW_C(t)=\sum_{e\in E}w_e(t)\le1$ gives $T(w)=\Omega_{q,a}(cd^2)$. Since $r-2c\ge0$, the two lower bounds imply
\[
    T(w)=\Omega_{q,a}\!\left(cd^2+(r-2c)d\right)
\]
up to a factor two. Taking the infimum over controls and combining with the spanning-forest upper bound proves Eq.~\eqref{eq:pairwise-time}.
\end{proof}

\subsection{Proof of Lemma~\ref{thm:boolean-spectrum}}
\begin{proof}
Every function on $\{0,1\}^h$ has a unique multilinear expansion, so the expansion of $V$ is an exact finite sum. Linearity of expectation and independence give
\begin{align*}
    \E[V(Z)]
    &=\sum_{A\subseteq[h]}v_A
      \E\!\left[\prod_{i\in A}Z_i\right]\\
    &=\sum_{A\subseteq[h]}v_A
      \prod_{i\in A}\E[Z_i]=\sum_{A\subseteq[h]}v_A
      \prod_{i\in A}\pi_i,
\end{align*}
including the convention that the empty product is one. This proves Eq.~\eqref{eq:boolean-substitution}.

Only the factors indexed by $i$ depend on $\theta_i$. Differentiating the finite sum therefore yields
\[
    \nabla_{\theta_i}J_V
    =\sum_{A\ni i}v_A
      \nabla_{\theta_i}\pi_i
      \prod_{i'\in A\setminus\{i\}}\pi_{i'},
\]
which is Eq.~\eqref{eq:boolean-gradient}. After learned means are substituted, the same calculation gives the diagonal derivative in Eq.~\eqref{eq:effective-diagonal-derivative}.
\end{proof}

\subsection{Proof of Theorem~\ref{thm:leap-flow}}
\begin{proof}
Apply Lemma~\ref{lem:selector-symmetry} with $N=N_j$. Uniform initialization lies in the fixed-point manifold, so all new selectors have a common competence $\pi(t)$ and equal wrong probabilities throughout the stage. The trajectory $\bar\pi(t)$ of the learned selectors need not be symmetric. It is already substituted into the complete objective and is required only to remain in $[a_0,1]^{O_j}$.

Fix a new selector $i$ and abbreviate
\[
    g_i(t)=\frac{\partial F_j}{\partial\pi_i}
      (\bar\pi(t),\pi(t)\one_{N_j}).
\]
Exactly as in the proof of Theorem~\ref{thm:direct-flow}, the logit of the correct choice and each wrong logit satisfy
\[
    \dot\lambda=g_i\pi(1-\pi),
    \qquad
    \dot\mu=-\frac{g_i}{d-1}\pi(1-\pi).
\]
Define the normalized derivative
\[\Gamma_{j,i}(\pi,\bar\pi)=\pi^{1-\leff_j}
(\partial F_j/\partial\pi_i)(\bar\pi,\pi\one_{N_j}).\]
Then $g_i=\Gamma_{j,i}(\pi,\bar\pi)\pi^{\leff_j-1}$. Since $d\pi/d(\lambda-\mu)=\pi(1-\pi)$, we obtain the exact nonautonomous scalar equation
\begin{equation}
    \dot\pi
    =\Gamma_{j,i}(\pi,\bar\pi(t))
      \frac{d}{d-1}\pi^{\leff_j+1}(1-\pi)^2.
    \label{eq:effective-stage-flow}
\end{equation}
Permutation invariance makes the diagonal partial derivatives equal, so the right-hand side is independent of the chosen new selector.

The lower bound $\Gamma_{j,i}\ge\gamma_j>0$ makes $\pi(t)$ strictly increasing until it reaches $a_1$. Along that interval,
\[
    \gamma_j\le\Gamma_{j,i}(\pi,\bar\pi(t))
    \le K_j\gamma_j.
\]
Taking the reciprocal of Eq.~\eqref{eq:effective-stage-flow}, integrating along the monotone trajectory from $1/d$ to $a_1$, and using these two inequalities gives
\[
    \frac{d-1}{K_j\gamma_jd}I
    \le T_j
    \le\frac{d-1}{\gamma_jd}I,
    \qquad
    I=\int_{1/d}^{a_1}
      \frac{du}{u^{\leff_j+1}(1-u)^2}.
\]
By Eq.~\eqref{eq:direct-time}, $(d-1)I/d=\cq T_{\leff_j}(a_1)$, which gives Eq.~\eqref{eq:stage-time}. As before, $I=\Theta_{a_1,\leff_j}(d^{\leff_j})$, which proves the single-stage rate. For an equality task, differentiation before imposing the diagonal gives
\[
    \frac{\partial F_j}{\partial\pi_i}
    =\cq\left(\prod_{k\in O_j}\bar\pi_k\right)
      \prod_{s\in N_j\setminus\{i\}}\pi_s.
\]
On the diagonal this is $\cq(\prod_{k\in O_j}\bar\pi_k)\pi^{\ell_j-1}$, and hence, with $\leff_j=\ell_j$,
\[
    \pi^{1-\ell_j}\frac{\partial F_j}{\partial\pi_i}
    =\cq\prod_{k\in O_j}\bar\pi_k
    \in[\cq a_0^{|O_j|},\cq].
\]
The choices $\gamma_j=\cq a_0^{|O_j|}$ and $K_j=a_0^{-|O_j|}$ are therefore valid. Positive equality gradients also make every learned competence nondecreasing, so once a learned selector enters $[a_0,1]$ it remains there without freezing. If $|S_j|\le h_{\max}$ for every $j$, all comparison constants are uniform over the stages.
\end{proof}

\end{document}